\documentclass[10pt,twocolumn]{article}
\usepackage{paperstyle}
\definecolor{prussianblue}{HTML}{003153}
\definecolor{papertext}{HTML}{1B2025}
\definecolor{rulegray}{HTML}{B8C4CE}
\definecolor{abstractbg}{HTML}{EEF3F7}
\definecolor{tablerowhighlight}{HTML}{DFEBF4}
\definecolor{traceblue}{HTML}{006D75}
\definecolor{restaterust}{HTML}{9D4D28}
\definecolor{softtrace}{HTML}{E6F3F2}
\definecolor{softrestatement}{HTML}{F8F0EB}
\AtBeginDocument{\color{papertext}\arrayrulecolor{rulegray}}
\colorlet{accent}{prussianblue}
\colorlet{headrulecolor}{rulegray}
\usepackage{xurl,hyperref,bookmark}
\newcommand{\paperheadline}{Learning Before the Question}
\newcommand{\papersubline}{How Rewording Disrupts Latent Transfer}
\newcommand{\papertitle}{\paperheadline: \papersubline}
\hypersetup{colorlinks=true,linkcolor=prussianblue,citecolor=prussianblue,urlcolor=prussianblue,pdftitle={\papertitle},pdfauthor={Omar Ramadan}}
\newcommand{\runningtitle}{\papertitle}
\newcommand{\sectionlinks}{%
  \roadmap{1}{Intro}{sec:intro}\navsep%
  \roadmap{2}{Related}{sec:related}\navsep%
  \roadmap{3}{Method}{sec:evaluation}\navsep%
  \roadmap{4}{Results}{sec:results}\navsep%
  \roadmap{5}{Discussion}{sec:discussion}\navsep%
  \roadmap{6}{Future Work}{sec:future-work}\navsep%
  \roadmap{7}{Conclusion}{sec:conclusion}}

\usetikzlibrary{arrows.meta,positioning}

\newcolumntype{L}[1]{>{\raggedright\arraybackslash}p{#1}}
\newcolumntype{Y}{>{\raggedright\arraybackslash}X}

\newcommand{\artifact}[1]{\nolinkurl{#1}}
\newcommand{\projectrepo}{https://github.com/oramada/latent-transfer-under-rewording}
\newcommand{\companionrepo}{\projectrepo/blob/e00b317385db94f48a1f280b3ea6604fefe524fa}
\newcommand{\weightsrepo}{https://huggingface.co/SunsetOnCordoba/latent-understanding-investigation/tree/a3fbf6dd36dedf1a178b28101fc4b5e7d4a60e4f}
\newcommand{\crossedrevision}{4c96e62acaba8a099c7b551cc42e7f5b3ee7f095}
\newcommand{\crossedrepo}{\projectrepo/blob/\crossedrevision}
\newcommand{\crossedtree}{\projectrepo/tree/\crossedrevision}
\newcommand{\releasebase}{\projectrepo/releases/download/research-results-v2}
\newcommand{\pp}{\,\text{pp}}

\newcommand{\resultsarchive}{\href{\releasebase/latent-learning-program-results-final.zip}{complete results archive}}
\newcommand{\twinarchive}{\href{\releasebase/frozen-learner-neurips-results.zip}{frozen-learner results archive}}
\newcommand{\originalarchive}{\href{\releasebase/original-frozen-device-results.zip}{original-device follow-up archive}}
\newcommand{\bodytable}{\small\setlength{\tabcolsep}{4pt}\renewcommand{\arraystretch}{1.18}}
\newcommand{\appendixtable}{\small\setlength{\tabcolsep}{4.5pt}\renewcommand{\arraystretch}{1.18}}
\newsavebox{\paperpanelcontent}
\NewDocumentEnvironment{paperpanel}{O{c} m}{%
  \begin{lrbox}{\paperpanelcontent}%
  \begin{minipage}[#1]{#2}%
}{%
  \end{minipage}%
  \end{lrbox}%
  \begingroup
  \setlength{\fboxsep}{3pt}%
  \leavevmode\kern-\fboxsep
  \raisebox{0pt}[\ht\paperpanelcontent][\dp\paperpanelcontent]{%
    \colorbox{abstractbg}{\usebox{\paperpanelcontent}}}%
  \kern-\fboxsep
  \endgroup
}
\newcommand{\ExecutionRows}{%
Bench & Inspection & 62.29 & 1.88 & 100.00 & 0.62 \\%
Bench & Service & 65.42 & 0.00 & 100.00 & 1.04 \\%
Worksheet & Inspection & 63.75 & 2.08 & 100.00 & 0.21 \\%
Worksheet & Service & 59.17 & 1.46 & 100.00 & 0.83 \\%
}
\newcommand{\UnfamiliarDiagnosisRows}{%
Faded features & \textemdash & 100.00/2.43 & 100.00/1.94 & 100.00/2.03 & 100.00/2.01 \\%
Restated features & \textemdash & 73.39/1.65 & 76.98/1.60 & 78.30/1.67 & 78.56/1.48 \\%
Full input & \textemdash & 3.12/2.81 & 2.08/2.19 & 4.17/4.06 & 5.42/4.79 \\%
Text only & \textemdash & 0.00/0.00 & 0.00/0.00 & 0.00/0.00 & 0.00/0.00 \\%
Candidate only & \textemdash & 0.00/0.00 & 0.00/0.00 & 0.00/0.00 & 0.00/0.00 \\%
Wiring hidden & \textemdash & 0.00/0.00 & 0.00/0.00 & 0.00/0.00 & 0.00/0.00 \\%
Untrained backbone & \textemdash & 0.00/0.00 & 0.00/0.00 & 0.00/0.00 & 0.00/0.00 \\%
Faded zero-label & 100.00/2.14 & \textemdash & \textemdash & \textemdash & \textemdash \\%
Restated zero-label & 78.96/1.51 & \textemdash & \textemdash & \textemdash & \textemdash \\%
Simulator & 100.00/100.00 & \textemdash & \textemdash & \textemdash & \textemdash \\%
}
\newcommand{\FamiliarDiagnosisRows}{%
Faded features & \textemdash & 100.00/1.86 & 100.00/2.14 & 100.00/1.82 & 100.00/1.77 \\%
Restated features & \textemdash & 71.74/1.48 & 75.71/1.34 & 77.05/1.51 & 77.20/1.35 \\%
Full input & \textemdash & 1.98/2.50 & 3.44/2.71 & 3.02/2.92 & 4.38/4.69 \\%
Text only & \textemdash & 0.00/0.00 & 0.00/0.00 & 0.00/0.00 & 0.00/0.00 \\%
Candidate only & \textemdash & 0.00/0.00 & 0.00/0.00 & 0.00/0.00 & 0.00/0.00 \\%
Wiring hidden & \textemdash & 0.00/0.00 & 0.00/0.00 & 0.00/0.00 & 0.00/0.00 \\%
Untrained backbone & \textemdash & 0.00/0.00 & 0.00/0.00 & 0.00/0.00 & 0.00/0.00 \\%
Faded zero-label & 100.00/1.72 & \textemdash & \textemdash & \textemdash & \textemdash \\%
Restated zero-label & 77.66/1.61 & \textemdash & \textemdash & \textemdash & \textemdash \\%
Simulator & 100.00/100.00 & \textemdash & \textemdash & \textemdash & \textemdash \\%
}
\newcommand{\StructuralRows}{%
25M & Diagnosis & Familiar & 100.00 & 4.01 & 28.20 & 0.00 \\%
25M & Diagnosis & Held out & 1.54 & 2.29 & 1.67 & 0.00 \\%
25M & Diagnosis, independent & Familiar & 100.00 & 4.66 & 27.29 & 0.00 \\%
25M & Diagnosis, independent & Held out & 1.67 & 2.32 & 2.08 & 0.00 \\%
25M & Compound intervention & Familiar & 100.00 & 1.67 & 19.61 & 0.00 \\%
25M & Compound intervention & Held out & 1.67 & 0.89 & 1.56 & 0.00 \\%
100M & Diagnosis & Familiar & 100.00 & 4.48 & 19.56 & 0.00 \\%
100M & Diagnosis & Held out & 2.94 & 1.54 & 2.73 & 0.00 \\%
100M & Compound intervention & Familiar & 100.00 & 2.14 & 17.97 & 0.00 \\%
100M & Compound intervention & Held out & 1.51 & 0.96 & 1.61 & 0.00 \\%
}

\newcommand{\OrderedReplayRows}{%
Authored text & 100M & Familiar & Familiar & 28.91 & 22.55 & 19.06 \\
Authored text & 100M & Familiar & Unfamiliar & 0.21 & 0.73 & 0.36 \\
Authored text & 100M & Unfamiliar & Familiar & 29.06 & 22.81 & 17.97 \\
Authored text & 100M & Unfamiliar & Unfamiliar & 0.31 & 0.42 & 0.42 \\
\addlinespace[3pt]
Authored text & 25M & Familiar & Familiar & 39.79 & 31.98 & 47.86 \\
Authored text & 25M & Familiar & Unfamiliar & 0.57 & 0.31 & 0.31 \\
Authored text & 25M & Unfamiliar & Familiar & 40.26 & 31.20 & 46.93 \\
Authored text & 25M & Unfamiliar & Unfamiliar & 0.52 & 0.21 & 0.21 \\
\addlinespace[3pt]
Synthetic & 100M & Familiar & Familiar & 6.88 & 100.00 & 68.07 \\
Synthetic & 100M & Familiar & Unfamiliar & 1.98 & 1.41 & 1.61 \\
Synthetic & 100M & Unfamiliar & Familiar & 6.51 & 100.00 & 67.60 \\
Synthetic & 100M & Unfamiliar & Unfamiliar & 2.19 & 1.93 & 1.41 \\
\addlinespace[3pt]
Synthetic & 25M & Familiar & Familiar & 62.55 & 100.00 & 100.00 \\
Synthetic & 25M & Familiar & Unfamiliar & 1.41 & 0.52 & 0.36 \\
Synthetic & 25M & Unfamiliar & Familiar & 62.66 & 100.00 & 100.00 \\
Synthetic & 25M & Unfamiliar & Unfamiliar & 1.35 & 0.42 & 0.68 \\
}
\newcommand{\CorrectedRemapRows}{%
25M & Diagnosis & Primary & 28.20 & 100.00 & 1.67 & 2.42 \\
25M & Diagnosis & Disjoint & 27.29 & 100.00 & 2.08 & 1.93 \\
25M & Compound intervention & New task & 19.61 & 100.00 & 1.56 & 1.12 \\
100M & Diagnosis & Primary & 19.56 & 100.00 & 2.73 & 2.63 \\
100M & Compound intervention & New task & 17.97 & 100.00 & 1.61 & 2.01 \\
}
\newcommand{\AuthorReplicationRows}{%
Familiar & 100.00 & 100.00 & 0.00 & 0.00 & [0.00, 0.00] & [0.00, 0.00] \\
Equal-author mean & 1.68 & 20.44 & 71.28 & 98.32 & [97.32, 99.32] & [98.03, 98.59] \\
A1 & 1.51 & 19.74 & 71.56 & 98.49 & [97.49, 99.49] & [97.92, 99.01] \\
A2 & 1.04 & 20.31 & 79.64 & 98.96 & [98.46, 99.45] & [98.54, 99.38] \\
A3 & 2.76 & 21.67 & 65.47 & 97.24 & [95.33, 99.15] & [96.51, 97.92] \\
A4 & 1.41 & 20.05 & 68.44 & 98.59 & [97.19, 100.00] & [98.02, 99.11] \\
A1F1 & 1.46 & 19.64 & 67.08 & 98.54 & [97.12, 99.96] & [97.81, 99.17] \\
A1F2 & 1.56 & 19.84 & 76.04 & 98.44 & [97.08, 99.80] & [97.60, 99.17] \\
A2F1 & 0.83 & 19.79 & 80.73 & 99.17 & [98.18, 100.15] & [98.54, 99.69] \\
A2F2 & 1.25 & 20.83 & 78.54 & 98.75 & [97.73, 99.77] & [98.02, 99.38] \\
A3F1 & 4.79 & 24.22 & 57.08 & 95.21 & [91.09, 99.33] & [93.85, 96.46] \\
A3F2 & 0.73 & 19.11 & 73.85 & 99.27 & [98.78, 99.76] & [98.75, 99.79] \\
A4F1 & 1.88 & 20.63 & 68.96 & 98.13 & [95.89, 100.36] & [97.19, 98.96] \\
A4F2 & 0.94 & 19.48 & 67.92 & 99.06 & [97.98, 100.14] & [98.44, 99.58] \\
}
\newcommand{\AuthorRepairRows}{%
Familiar & 100.00 & 100.00 & 100.00 & 100.00 & 100.00 & 0.00 \\
Equal-author mean & 1.68 & 38.24 & 42.51 & 37.50 & 39.10 & 4.27 \\
A1 & 1.51 & 1.51 & 41.56 & 0.00 & 37.50 & 40.05 \\
A2 & 1.04 & 50.63 & 52.81 & 50.00 & 53.44 & 2.19 \\
A3 & 2.76 & 50.36 & 23.75 & 50.00 & 15.47 & -26.61 \\
A4 & 1.41 & 50.47 & 51.93 & 50.00 & 50.00 & 1.46 \\
A1F1 & 1.46 & 1.46 & 78.75 & 0.00 & 75.00 & 77.29 \\
A1F2 & 1.56 & 1.56 & 4.38 & 0.00 & 0.00 & 2.81 \\
A2F1 & 0.83 & 100.00 & 100.00 & 100.00 & 100.00 & 0.00 \\
A2F2 & 1.25 & 1.25 & 5.63 & 0.00 & 6.88 & 4.38 \\
A3F1 & 4.79 & 100.00 & 43.13 & 100.00 & 30.94 & -56.88 \\
A3F2 & 0.73 & 0.73 & 4.38 & 0.00 & 0.00 & 3.65 \\
A4F1 & 1.88 & 100.00 & 100.00 & 100.00 & 100.00 & 0.00 \\
A4F2 & 0.94 & 0.94 & 3.85 & 0.00 & 0.00 & 2.92 \\
}
\newcommand{\AuthorRepairOmissionRows}{%
A1 & 50.49 & 42.83 & -7.66 \\
A2 & 34.11 & 39.08 & 4.97 \\
A3 & 34.20 & 48.77 & 14.57 \\
A4 & 34.17 & 39.38 & 5.21 \\
}
\newcommand{\AuthorRepairPlotData}{133/A1F1/1.46/78.75,119/A1F2/1.56/4.38,105/A2F1/100.00/100.00,91/A2F2/1.25/5.63,77/A3F1/100.00/43.13,63/A3F2/0.73/4.38,49/A4F1/100.00/100.00,35/A4F2/0.94/3.85}
\newcommand{\TwinFamilyRows}{%
Test A & 37.03 & [58.44, 67.34] & 37.89 & [57.42, 66.80] \\
Test B & 100.00 & [0.00, 0.00] & 0.00 & [100.00, 100.00] \\
Test C & 20.47 & [76.25, 82.66] & 100.00 & [0.00, 0.00] \\
Test D & 37.03 & [58.44, 67.34] & 100.00 & [0.00, 0.00] \\
Test E & 100.00 & [0.00, 0.00] & 37.89 & [57.42, 66.80] \\
Test F & 23.91 & [72.50, 79.53] & 0.00 & [100.00, 100.00] \\
}
\newcommand{\TwinRepairRows}{%
Device & Mean & 60.16 & 27.97 & 67.19 & 7.03 & [3.44, 10.94] \\
Device & Fresh A & 20.31 & 20.31 & 100.00 & 79.69 & [75.31, 84.06] \\
Device & Fresh B & 100.00 & 35.63 & 34.38 & -65.63 & [-71.88, -59.38] \\
Maze & Mean & 15.63 & 15.63 & 99.87 & 84.24 & [81.38, 87.37] \\
Maze & Fresh A & 31.25 & 31.25 & 99.87 & 68.62 & [63.02, 74.87] \\
Maze & Fresh B & 0.00 & 0.00 & 99.87 & 99.87 & [99.61, 100.00] \\
}
\newcommand{\FreshPairBehaviorRows}{%
25M restated & 68.80 & 33.93 & 5.30 \\
25M ordered & 77.66 & 37.71 & 5.13 \\
25M faded & 71.28 & 31.33 & 5.85 \\
100M ordered & 67.21 & 40.19 & 4.73 \\
}

\begin{document}
\title{\bfseries\color{black}\paperheadline:\\\papersubline}
\author{Omar Ramadan\\[1pt]
  \normalsize Whiting School of Engineering, Johns Hopkins University\\[3pt]
  \normalsize\href{mailto:oramada1@jh.edu}{oramada1@jh.edu}\\[3pt]
  \normalsize\href{\projectrepo}{\raisebox{-.2em}{\includegraphics[height=1.1em]{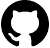}}\,\textbf{GitHub}}\qquad
  \href{\weightsrepo}{\raisebox{-.25em}{\includegraphics[height=1.2em]{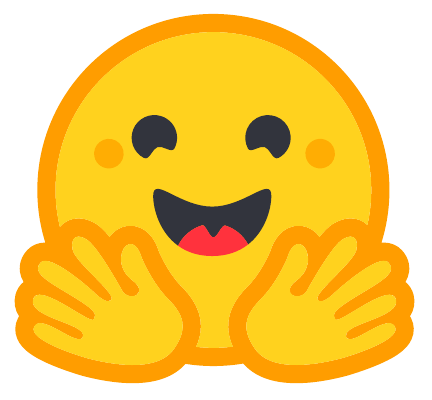}}\,\textbf{Hugging Face}}}
\date{}
\twocolumn[{%
\vspace*{-2.5em}
\pdfbookmark[0]{\papertitle}{abstract}
\maketitle
\thispagestyle{plain}
\begin{overviewbox}
\color{papertext}
Can models use what they learned earlier when a task is described in new words? We test this by changing a single connection in a device and rewording descriptions of both versions. In separate device and maze experiments, we reword questions after the models have observed each world and their states are frozen. Across 160 held-out rewiring pairs, the six frozen models trained with faded reasoning traces scored 100\% in familiar wording and averaged 1.68\% across eight rewording families, with a pair counted as correct only when both device outputs were correct. In the late-query tests, giving the models verified fields such as the maze goal restored accuracy, and deterministic replay solved both tasks from the informative logs and those fields. A model can have enough information to answer a question and still fail when it is phrased differently.

\medskip
\begingroup
\definecolor{mazeink}{HTML}{203B4D}
\definecolor{mazeframe}{HTML}{DCE9F3}
\definecolor{mazeborder}{HTML}{B4C9D9}
\definecolor{mazefloor}{HTML}{FFFCF3}
\definecolor{mazepath}{HTML}{6B9BC0}
\definecolor{mazeblue}{HTML}{205A86}
\definecolor{mazebluelight}{HTML}{5085B0}
\definecolor{mazegoal}{HTML}{EBAF3D}
\definecolor{mazegoaloutline}{HTML}{A77422}
\definecolor{mazegrid}{HTML}{CCD9E3}
\newcommand{\MazeBoard}{%
  \path[rounded corners=5pt,fill=mazeborder!34] (0,2) rectangle (130,102);
  \path[rounded corners=5pt,draw=mazeborder,fill=mazeframe,line width=.55pt]
    (0,0) rectangle (130,100);
  \path[draw=mazeink,fill=mazefloor,line width=2pt]
    (5,5) rectangle (125,95);
  \draw[mazeink,line width=2pt,line cap=round,line join=round]
    (95,65) -- (35,65) -- (35,35) -- (125,35);
}
\newcommand{\MazePosition}{%
  \shade[ball color=mazeblue] (50,80) circle (5.6pt);
}
\newcommand{\MazeStar}{%
  \fill[mazegoal!15!mazefloor] (110,20) circle (11pt);
  \begin{scope}[shift={(110,20)}]
    \path[draw=mazegoaloutline,fill=mazegoal,line join=round]
      (0,-8.5) -- (2.1,-2.8) -- (8.1,-2.5) -- (3.5,1.2) -- (5,7)
      -- (0,3.8) -- (-5,7) -- (-3.5,1.2) -- (-8.1,-2.5) -- (-2.1,-2.8) -- cycle;
  \end{scope}%
}
\tikzset{
  maze panel title/.style={anchor=west,inner sep=0pt,text=prussianblue,
    font=\fontsize{12}{14}\selectfont\bfseries},
  maze step title/.style={inner sep=0pt,text=prussianblue,font=\small\bfseries},
  maze step note/.style={inner sep=0pt,align=center,font=\footnotesize},
  maze condition/.style={anchor=west,inner sep=0pt,font=\fontsize{10.2}{12}\selectfont},
}

\noindent\resizebox{\linewidth}{!}{%
  \begin{tikzpicture}[x=1pt,y=-1pt]
    \path[use as bounding box] (0,0) rectangle (480,177);
    \fill[abstractbg!70!white] (0,0) rectangle (480,177);
    \node[maze panel title] at (6,11) {A};
    \node[maze panel title] at (23,11) {Maze exploration before goal reveal};

    \node[maze step title] at (73,30) {Explore the maze};
    \node[maze step title] at (240,30) {Reveal the goal};
    \node[maze step title] at (407,30) {Choose the first move};

    \begin{scope}[shift={(8,43)}]
      \MazeBoard
      \draw[mazepath,line width=.9pt,line cap=round,dash pattern=on .1pt off 4.3pt]
        (111,20) -- (20,20) -- (20,80) -- (110,80) -- (110,50) -- (54,50);
      \MazePosition
    \end{scope}
    \begin{scope}[shift={(175,43)}]
      \MazeBoard
      \MazeStar
      \MazePosition
    \end{scope}
    \begin{scope}[shift={(342,43)}]
      \MazeBoard
      \MazeStar
      \draw[-{Stealth[length=5pt,width=5pt]},mazeblue,line width=1.45pt]
        (50,80) -- (21,80);
      \MazePosition
    \end{scope}
    \draw[-{Stealth[length=4pt,width=4pt]},mazebluelight,line width=.6pt]
      (148,93) -- (167,93);
    \draw[-{Stealth[length=4pt,width=4pt]},mazebluelight,line width=.6pt]
      (315,93) -- (334,93);

    \node[maze step note] at (73,154) {No goal yet};
    \node[maze step note] at (73,166) {Dots show earlier moves.};
    \node[maze step note] at (240,154) {``Which way first to reach the star?''};
    \node[maze step note] at (240,166) {``What's my first step toward the star?''};
    \node[maze step note,text=mazeblue,font=\footnotesize\bfseries] at (407,154)
      {Correct first move};
    \node[maze step note] at (407,166) {Use the map learned earlier.};
  \end{tikzpicture}%
}\par
\vspace{10pt}
\noindent\resizebox{\linewidth}{!}{%
  \begin{tikzpicture}[x=1pt,y=-1pt]
    \path[use as bounding box] (0,0) rectangle (480,143);
    \fill[abstractbg!70!white] (0,0) rectangle (480,143);
    \node[maze panel title] at (6,15) {B};
    \node[maze panel title] at (23,15) {First-move accuracy under rewording};
    \node[maze condition,font=\small,text=papertext!78] at (23,31)
      {The system used the same learned maze state in all three conditions.};

    \foreach \tick in {0,50,100}{%
      \draw[mazegrid,line width=.55pt] ({158+2.56*\tick},45) -- ({158+2.56*\tick},116);
      \node[font=\footnotesize,inner sep=0pt,text=papertext!78]
        at ({158+2.56*\tick},127) {\tick\%};
    }
    \draw[mazegrid,line width=.55pt] (158,116) -- (414,116);
    \foreach \row/\condition/\score/\barcolor in {
      55/Familiar wording/100/mazeblue,
      77/Reworded queries/45.96/mazebluelight,
      99/Verified query fields/100/mazeblue}{%
      \node[maze condition] at (23,\row) {\condition};
      \fill[\barcolor] (158,{\row-5}) rectangle ({158+2.56*\score},{\row+5});
      \node[maze condition,font=\fontsize{10.2}{12}\selectfont\bfseries,text=prussianblue]
        at ({166+2.56*\score},\row) {\score\%};
    }
  \end{tikzpicture}%
}\par
\captionsetup{font=footnotesize}

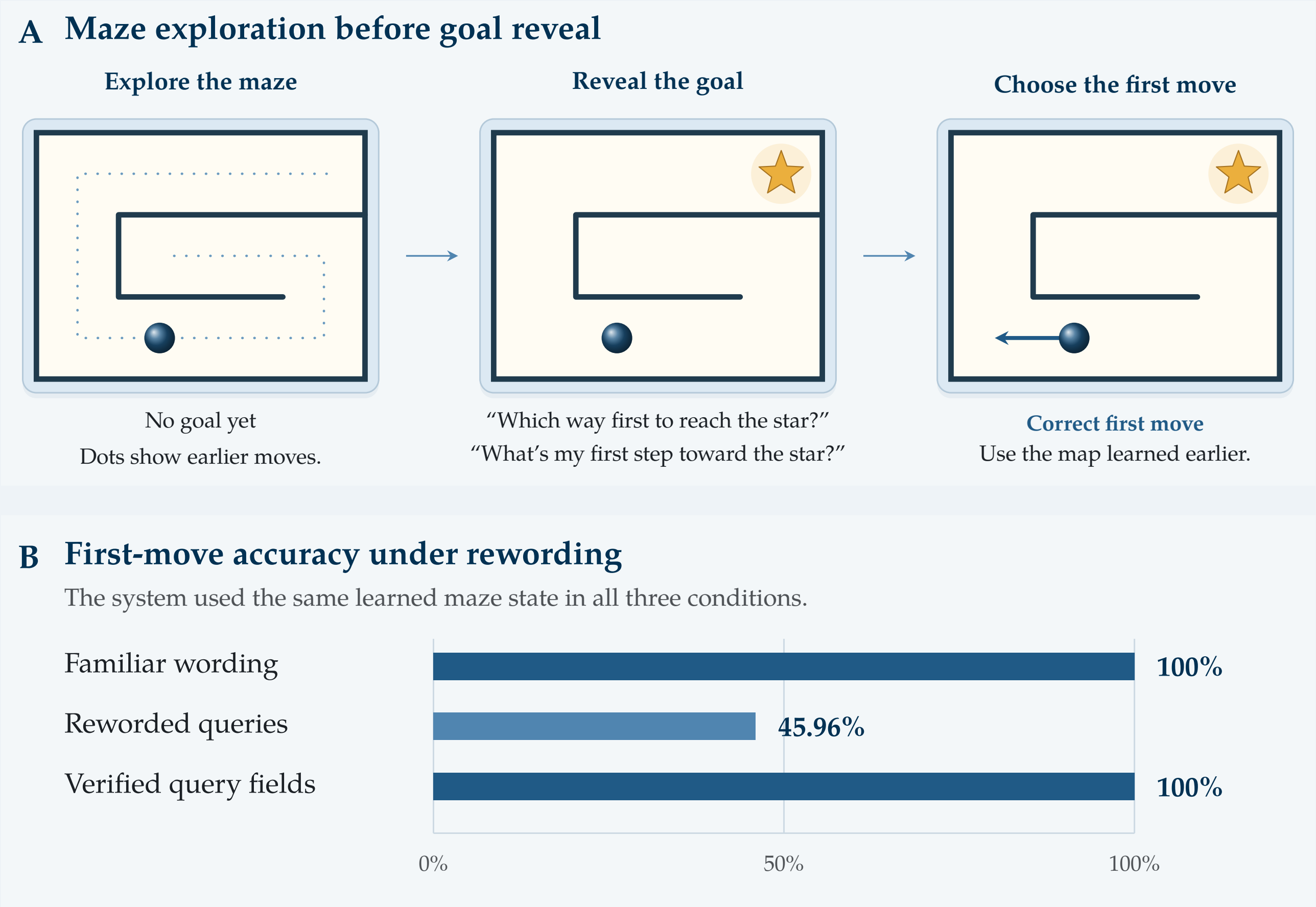
\captionof{figure}{\textbf{Latent transfer in a maze.} (A) The learner observes maze transitions before the goal is revealed. For the illustrated goal, the correct first move is left. (B) In the informative maze trials, rewording reduced first-move accuracy from 100\% to 45.96\%. Supplying verified query fields restored 100\% with the learned maze state held fixed (Table~\ref{tab:twin-main}).}\label{fig:concept}
\endgroup

\end{overviewbox}
}]
\clearpage

\section{Introduction}\label{sec:intro}
A model trained to predict a device's output can later use those predictions to identify a change in its wiring. An agent that explores a maze before receiving a goal can use the transitions it observed to choose a first move. In both cases, the system acquires information before the task is specified. We call its later use \emph{latent transfer} and ask how reliably it works when the same device or task is described in different words.

We study this question in two settings. In the first, we replace a single connection in a device so that the correct output changes, then describe both versions in familiar and unfamiliar wording. We use the same pair in both wordings to see whether the model still responds correctly to the change in wiring. In the second, we vary how much a learner can infer from a device or maze history and how a later query is phrased. The query arrives after the state has been frozen (Figure~\ref{fig:concept}).

We examine three research questions.
\begin{enumerate}
\item \textbf{Does execution survive rewording?} We test whether frozen models give the correct outputs for both members of a rewiring pair and whether a verified graph or a learned rewrite recovers performance.
\item \textbf{Can a forward model support later diagnosis?} We test whether scores from the frozen model can identify which candidate edit caused an observed output change.
\item \textbf{How do early evidence and query wording affect a later decision?} We vary whether the observations identify the answer, then compare familiar and unfamiliar queries with verified query fields.
\end{enumerate}

In familiar wording, the device models could predict outputs on held-out wiring and use those predictions to identify the correct edit from a list of candidates. Rewording sharply reduced performance on both tasks. In the twin-world experiments, we could test the effect of wording directly by keeping the learned state fixed. When the observations contained enough evidence, giving the models verified query fields, such as the maze goal, restored accuracy. Deterministic replay also solved both tasks from the informative observation logs and verified fields.

\section{Background and Related Work}\label{sec:related}
\paragraph{Learning before goal disclosure}
Tolman and Honzik measured how maze performance changed when reinforcement was introduced after a period of exploration \citep{tolmanhonzik1930}. Tolman interpreted the improvement as evidence that learners had acquired relationships they could use once a goal became relevant \citep{tolman1948}. Reward-free reinforcement learning formalizes the separation between gathering experience and planning for later reward functions, and successor features exploit dynamics shared across changes in reward \citep{jin2020,barreto2017}. We study how a planner uses information gathered before the goal is known to choose its first move or route.

\paragraph{What a model learns and what it can use}
\citet{lampinen2026} find that models can report a learned mapping yet struggle to apply it to new inputs, and examine episodic memory as a way to support reuse. \citet{okita2026} distinguishes whether counterfactual information is present in the history, retained in the state, and usable by a predictor. In the twin-world experiments, we vary whether the observations identify the answer and then reword the same late question. In the device experiments, we test whether performance on unseen wiring carries over to alternative descriptions and whether a frozen forward model suffices for diagnosis when candidate edits are supplied.

\paragraph{Invariance to wording and sensitivity to rewiring}
CheckList distinguishes changes that should leave an answer invariant from those that should produce a specified response \citep{ribeiro2020}. Paraphrase and Solve shows that mathematical reasoning can vary with wording \citep{zhou2024}. We combine both kinds of change in the device experiment. The simulator gives different answers for the two wiring configurations and the same answer for every rendering of either configuration. This design also lets us ask whether the advantage of trace training persists across wordings.

\paragraph{Probes and interventions}
Synthetic environments expose the ground-truth variables needed to test what a model tracks \citep{li2023}. Interchange interventions test whether changing a state produces the corresponding change in the output \citep{geiger2021,geiger2025}. We fit a probe to predict which source feeds an input port. We also give the frozen model a verified graph and test targeted changes to its internal state. Each test uses its own reference and controls.

\section{Method}\label{sec:evaluation}
\subsection{Devices, rules, and rewiring}
Each synthetic device has four named sources and two computation nodes. Each node takes its inputs in order and uses a rule table to produce a digit from 0 to 4. Connections have no cycles, so the simulator evaluates nodes as their inputs become available. The last node gives the output. The authored-text setting uses larger graphs with the same output digits.

In a \emph{rewiring pair}, one input takes a different source. We keep the source values and rules fixed and require the output to change. An audit checks that each description preserves the intended wiring, input order, and simulator output.

\paragraph{Original panel (320 pairs per wiring condition)}
In each environment, the original evaluation uses 320 new pairs per wiring stratum. The held-out stratum uses motifs absent from training. Each stratum has 80 pairs per familiar and unfamiliar template combination, for four combinations. We retain the original prompts and checkpoint records for replay.

We compare three training arms with six paired initializations per setting. Restatements give the device description and final output. Ordered traces add worked intermediate computations for both devices in a rotating quarter of the training pairs each epoch. Faded traces annotate every device document for the first quarter of the epochs, then switch to answer-only targets. The two schedules match cumulative trace exposure (Appendix~\ref{app:trace-schedule}). We replay the ordered-trace checkpoints on the original crossed panel.

\paragraph{New-wording panel (160 held-out pairs)}
In the confirmation test, we use 160 new pairs. The two devices in each pair differ at the same designated input of the first computation node. We render each pair in familiar wording and in eight new wording families. Four independent AI authoring runs produce two test families apiece from a brief that specifies graph roles, vocabulary, length, and the answer cue. A fifth run supplies development templates. The test authors have no access to scores, the original templates, repair examples, or one another's submissions. Before scoring, three authors each replace one term outside the model's vocabulary. For each family, the audit reconstructs all ten graph fields from the prompt text and checks the output and the positions marked for analysis. We retain the original tokenizer and answer scorer.

\paragraph{Metrics and uncertainty}
Let $(g_0,g_1)$ be a rewiring pair with simulator outputs $y_j$. For renderer $T_w$ and model prediction $\hat y$, strict pair accuracy averages the indicator
\[
  S(g_0,g_1,w)=
  \prod_{j=0}^{1}\mathbf{1}\{\hat y(T_w(g_j))=y_j\}.
\]
We count ties for the highest digit score as errors. We also report per-device accuracy and how often a model predicts the same digit for both devices. To estimate agreement expected from the digit frequencies alone, we shuffle predictions within each template family and motif. The shuffle breaks the pairing and preserves those frequencies. In the confirmation, we average each author's two families and give the four authors equal weight. We report 95\% paired Student intervals across training seeds and 95\% bootstrap intervals based on resampling rewiring pairs within each motif. Both intervals apply to the tested wording families. Each bootstrap sample keeps all renderings of a pair together.

\begin{figure*}[t]
\begin{paperpanel}{\linewidth}
\centering
\noindent\begin{minipage}{\textwidth}
\begingroup
\setlength{\fboxsep}{9pt}
\newcommand{\MiniDevice}[2]{%
  \begin{tikzpicture}[x=1pt,y=1pt,baseline=-1pt,font=\scriptsize,
    arrow/.style={-{Latex[length=2.6pt,width=2.5pt]},line width=.55pt}]
    \path[use as bounding box] (-2,-7) rectangle (43,24);
    \node[inner sep=0pt] (n) at (4,19) {$n$};
    \node[inner sep=0pt,text=prussianblue] (port) at (33,19) {$#1=#2$};
    \node[draw=prussianblue,rounded corners=1pt,inner sep=1.2pt] (r) at (19,-1) {$r$};
    \draw[arrow] (n.south)--(r.north west);
    \draw[arrow,prussianblue,line width=.85pt] (port.south)--(r.north east);
  \end{tikzpicture}}
\noindent\colorbox{abstractbg}{%
\begin{minipage}{\dimexpr\textwidth-2\fboxsep\relax}
\noindent
\begin{minipage}[t]{.59\linewidth}
\vspace{0pt}\small\raggedright
\textbf{Illustrative rewiring pair}\par\smallskip
Inputs $a=1$, $b=2$, $c=2$, $d=4$. Both nodes add modulo~5.
Node $n$ takes $(a,b)$, so $n=3$.\par\medskip
\setlength{\tabcolsep}{5pt}
\renewcommand{\arraystretch}{1.36}
\begin{tabularx}{\linewidth}{@{}L{.18\linewidth}YY>{\centering\arraybackslash}p{.12\linewidth}@{}}
\toprule
& \shortstack[l]{\textbf{Familiar template}\\bench} & \shortstack[l]{\textbf{Alternative template}\\inspection} & \shortstack{\textbf{Correct}\\\textbf{output}}\\
\midrule
\textbf{Device A}\newline\MiniDevice{c}{2}
  & $r$ adds $n$ and \textbf{\color{prussianblue}$c=2$}.\newline\textbf{Final output:} \rule{.8em}{.35pt}
  & Port 1 of $r$ takes $n$. Port 2 takes \textbf{\color{prussianblue}$c=2$}.\newline\textbf{Final output:} \rule{.8em}{.35pt}
  & \textbf{0}\\
\midrule
\textbf{Device B}\newline\MiniDevice{d}{4}
  & $r$ adds $n$ and \textbf{\color{prussianblue}$d=4$}.\newline\textbf{Final output:} \rule{.8em}{.35pt}
  & Port 1 of $r$ takes $n$. Port 2 takes \textbf{\color{prussianblue}$d=4$}.\newline\textbf{Final output:} \rule{.8em}{.35pt}
  & \textbf{2}\\
\bottomrule
\end{tabularx}\par\medskip
\textbf{Scoring.} A pair is correct if the model predicts 0 for A and 2 for B.\par
\end{minipage}\hfill
\begin{minipage}[t]{.376\linewidth}
\vspace{0pt}\small\raggedright
\textbf{Pairs with both outputs correct (\%)}\par
25M synthetic models, held-out wiring\par\medskip
\centering
\resizebox{\linewidth}{!}{\begin{tikzpicture}[x=1pt,y=1pt,font=\footnotesize]
  \path[use as bounding box] (0,-44) rectangle (176,111);
  \foreach \y in {16,54,92} {\draw[rulegray,line width=.35pt] (24,\y)--(138,\y);}
  \node[anchor=east,text=papertext!70] at (21,92) {100};
  \node[anchor=east,text=papertext!70] at (21,54) {50};
  \node[anchor=east,text=papertext!70] at (21,16) {0};
  \draw[traceblue,line width=1.35pt] (37,92)--(135,17.2768);
  \draw[restaterust,line width=1.3pt,densely dashed] (37,64.45)--(135,17.254);
  \fill[traceblue] (37,92) circle (2.15pt);
  \fill[traceblue] (135,17.2768) circle (1.65pt);
  \fill[restaterust] (35,62.45) rectangle (39,66.45);
  \draw[restaterust,line width=.8pt] (132.4,14.654) rectangle (137.6,19.854);
  \node[anchor=west,text=traceblue,font=\small\bfseries] at (33,103) {100\%};
  \node[anchor=west,text=restaterust,font=\small\bfseries] at (23,74) {63.75\%};
  \node[anchor=north west,align=left,fill=white,draw=rulegray,rounded corners=2pt,
    inner sep=4pt,font=\scriptsize] at (104,99)
    {New wording\\[2pt]\textcolor{traceblue}{Faded 1.68\%}\\\textcolor{restaterust}{Restated 1.65\%}};
  \node[anchor=north,align=center] at (37,2) {Familiar\\templates};
  \node[anchor=north,align=center] at (132,2) {New families\\(8)};
  \draw[traceblue,line width=1.3pt] (12,-33)--(26,-33);
  \fill[traceblue] (19,-33) circle (1.75pt);
  \node[anchor=west,text=traceblue,font=\footnotesize\bfseries] at (29,-33) {Faded traces};
  \draw[restaterust,line width=1.2pt,densely dashed] (89,-33)--(103,-33);
  \fill[restaterust] (94.3,-34.7) rectangle (97.7,-31.3);
  \node[anchor=west,text=restaterust,font=\footnotesize\bfseries] at (105,-33) {Restatements};
\end{tikzpicture}}
\end{minipage}\par\medskip
\end{minipage}}\par
\endgroup
\end{minipage}
\caption{Execution on 160 rewiring pairs with held-out wiring. The left panel illustrates how a pair is scored. Its example templates are separate from the eight new wording families in the evaluation. The right panel reports strict pair accuracy for six 25M checkpoints per training arm. The scores for new wording weight the four AI authoring runs equally.}\label{fig:opening}
\end{paperpanel}
\end{figure*}
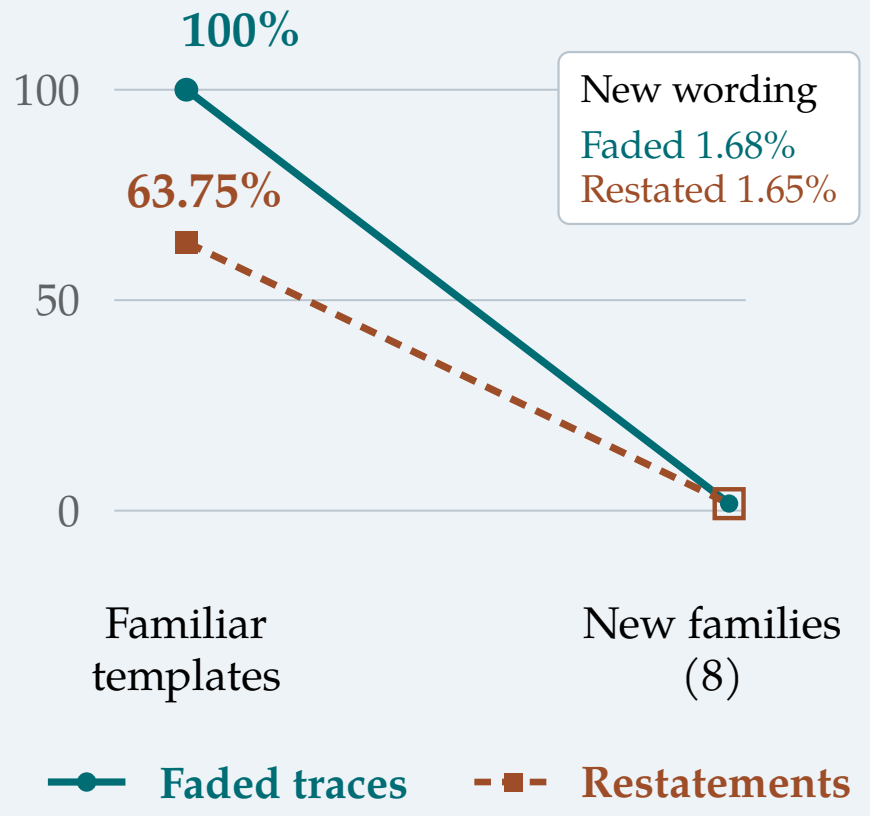

Figure~\ref{fig:opening} shows how we score a rewiring pair under each wording.

\subsection{Recovery and input-level repair}
We test whether a probe can identify which source feeds the rewired input using the frozen model's hidden state. The primary assay reads the 25M faded-trace model's residual state at the end of the connection clause after block index 4. We fit the same type of multinomial classifier to hidden features from the trained model, input features, or hidden features from an untrained model. We also compare a frequency baseline fitted to the training labels and an audited parser that reads the graph directly. Each learned method receives 128 fitting pairs, giving 256 labeled devices in three renderings, with separate graphs for development. We compare the resulting source predictions with the model's output digits on the same items. A separate diagnostic fits one reader per graph field and rerenders the combined predictions as a device description.

\paragraph{Development check for the hidden-state edit}
We use one device's hidden state to construct an edit to the other's. The edit aims to make the model use the donor's source at the rewired input. We count a switch only if the model predicts the expected output in both directions. At each scale, we test two token positions and three depths, with two seeds and 64 development pairs per seed. Controls use no change, a same-source donor, a width-matched edit, or an irrelevant position. To proceed, both seeds must improve switch accuracy by at least five points over the no-change and width-matched controls, recover the target source at least 65\% of the time, preserve at least 95\% of other port predictions, and lose at most five points on pairs with equal source values (Appendix~\ref{app:original-followup}).

\paragraph{Recovery through familiar input}
We compare the original prompt with an exemplar rewrite, a learned slot-alignment rewrite, and the verified graph in familiar wording. Both rewrites infer a graph from the prompt and express it in familiar wording. The aligner predicts connections, rule identities, and leaf values from the prompt. The exemplar method uses the same labeled development prompts to match parts of the input to known graph roles. Each receives 768 annotated prompts and one forward pass per test item. The verified-graph condition supplies the graph directly. We prespecified a practical gain of at least five points over the exemplar method, a 95\% paired interval above zero, and no loss greater than five points for any author or under familiar wording.

\subsection{Later tasks on frozen devices}\label{sec:late-method}
We freeze the forward model before introducing diagnosis. Each diagnosis case supplies a device, an observed output change, and three candidate edits. For example, if a device changes from output 0 to output 2, the task is to identify the edit that produces 2. Each candidate replaces a source at an ordered input, and exactly one candidate reproduces the observed digit in the simulator. We render each edited device in full before scoring it with the frozen model.

Each diagnosis group has three cases with shared rules, wiring motif, candidate order, and the same source values and outputs, including repeats. We vary the assignments so each candidate is correct once. All three decisions must be correct. A separate task tests edits to both a connection and a source value.

The fitted readout ranks candidates using projected hidden features, forward probabilities, and output indicators. The primary fit uses 32 groups, or 96 labels. We evaluate the same fitted weights under both wordings. A matched full-input readout uses parsed graph and text features with the same label budget and regularization search. We also rank each edit $e$ using the forward model's probability of the observed digit alone,
\[
    p_{\theta}\big(y_{\mathrm{obs}}\mid T_w(g\oplus e)\big).
\]
This ranking requires no diagnosis labels. If the predictor accurately evaluates each edited device, the observed digit identifies the matching candidate. The simulator provides an exact reference.

\paragraph{Consistency and output conventions}
At each scale, we compare the training conditions across four paired seeds. Within each seed, the arms start from the same warmed-up model. The coherent arm uses the true dependent outputs, the disrupted arm shuffles those outputs within strata to preserve their frequencies, and the remapped arm shifts the final digit by one modulo five while preserving the computation. We match the prompt stream, optimizer updates, and primitive rehearsal. Forward validation scores the remapped arm in its trained convention. The original diagnosis scorer looked up the probability of the unshifted digit. The corrected scorer reads the probability at $(y_{\mathrm{obs}}+1)\bmod 5$ and keeps the native starting and goal values as features. We refit the readout using the corrected probabilities and the original checkpoints and splits.

\subsection{Twin worlds and late queries}\label{sec:twin-method}
We train separate device and maze systems, each with a query parser. A twin pair consists of two worlds $v_0$ and $v_1$ with different correct answers to the same later query $q$. In the ambiguous condition, both worlds give the learner an identical transcript. With the prior, query, and fitting data fixed within the pair, any answer distribution $p$ satisfies
\[
   \tfrac12 \big(p(y_0\mid q,H)+p(y_1\mid q,H)\big)\le \tfrac12
   \qquad(y_0\ne y_1).
\]
Here $H$ is the shared history. In the informative condition, we replace one record in each world's history. That record lets an oracle distinguish the correct answers from the logs, while both worlds still receive the same query. The simulator verifies the transcript, the identifying observation, and the correct answer independently. Test worlds are disjoint from the fitting and development worlds. We save each state before presenting the query and verify that ambiguous twins have identical saved states (Appendix~\ref{app:twin-followup}).

\paragraph{World learners and observation streams}
The device learner sees eight trials under public rules. One input has four candidate sources, and the learner must infer which one feeds it. The 228,489-parameter model uses features that check each candidate against the rules and observed outputs. It trains on output values without port labels. Two neural pilots without these features fell below the development threshold.

The 229,456-parameter maze learner sees 48 one-step trials with resets and no goal or reward. Training targets include simulator transitions for actions absent from the log. At test time, predicted transitions and known grid geometry give a map. A shared breadth-first planner chooses the first action once it sees the goal.

\paragraph{Interfaces, interventions, and scoring}
We evaluate six new training seeds per system on 320 device pairs and 128 maze pairs. Half of the device pairs have held-out wiring motifs. Each maze generator contributes 64 pairs, and training includes both generators. We test familiar wording, six rewording families written by one author, and verified query fields. All query formats use the same frozen state. For devices, we score the final digit for new inputs. For mazes, we score the first action before feedback. Per-world accuracy counts each world separately. Strict device pair accuracy requires both answers to be correct.

We intervene on the decoded source in a device or edge in a maze. We compare the correct value with the other twin's value, a sham that rewrites the original value, an irrelevant change, and masking followed by restoration. We also use a minimum-norm hidden-state update to change the designated port-logit margin at the prespecified decoder-visible site. We score switches separately in each direction. Secondary tests ask for the source name, change the maze objective, or fit a linear readout to frozen features.

We use development data to select a parser that converts different query phrasings into a standard set of fields. We evaluate it on separate repair panels. The parser trained only on familiar wording receives the same number of labeled examples. An augmentation control masks clause context. We keep the world learner fixed.

\subsection{Explicit-map late-goal control}\label{sec:maze-method}
A separate navigation experiment tests the value of an explicit map when the goal is announced late. Each of two generators supplies 32 connected $9\times9$ mazes with four evaluation starts apiece. Before goal disclosure, the agent collects 24 trajectories of 12 transitions without external reward. We exclude evaluation starts and their incident transitions from these logs, freeze the logs, and sample a goal at an oracle distance of four to 48 steps. The map stores the most frequently observed destination for each state and action. At goal disclosure, planners with and without prior exposure receive the same coordinates and locally legal actions. The map stays fixed throughout the first trajectory.

We average success across starts within each maze and evaluate paired differences with an exact sign test. To measure route efficiency even when both planners succeed, we also report normalized path loss, $(\min(L,48)-L^\star)/48$, where $L^\star$ is the oracle distance and an unsuccessful trajectory is assigned $L=48$. Appendix~\ref{app:mazes} gives the exposure controls, adaptation budgets, goal variants, and memory limits.

\Needspace{9\baselineskip}
\section{Results}\label{sec:results}
\subsection{Execution accuracy under rewording}\label{sec:crossed}
The six 25M faded-trace checkpoints solve every held-out rewiring pair in familiar wording. Across eight new wording families on the same 160 pairs, strict accuracy drops to 1.68\% (Figure~\ref{fig:opening}), a decline of $98.32\pp$ (95\% seed CI $[97.32,99.32]$, whole-pair CI $[98.03,98.59]$). Accuracy ranges from 0.73\% to 4.79\% across families and stays below 2\% when we omit any one authoring run. The ordered and restated checkpoints also lose accuracy. For the selected 100M ordered checkpoints, accuracy falls from 100\% to 1.55\%. We knew their familiar-wording accuracy when we selected them.

Table~\ref{tab:replication-main} compares the original and new-wording panels. On the original held-out wiring panel, both 25M trace arms reach 100\% in familiar wording. At 100M, ordered traces reach 100\% and faded traces reach 67.60\%. All four trace-trained cohorts score below 2\% after rewording. Appendix~\ref{app:historical-merged} reports the full synthetic and authored-text results.

\begin{table}[b]
\begin{paperpanel}{\linewidth}
\bodytable
\caption{Strict pair accuracy (\%) on synthetic devices with held-out wiring. Both wording conditions use the same devices within a panel. The eight new wording families are averaged with equal weight per authoring run. Dashes denote untested cohorts.}\label{tab:replication-main}
\begin{tabularx}{\linewidth}{@{}Yr@{\hspace{5pt}}rr@{\hspace{5pt}}rr@{}}
\toprule
& & \multicolumn{2}{c}{\shortstack{Original\\320 pairs}} & \multicolumn{2}{c}{\shortstack{New wording\\160 pairs}}\\
\cmidrule(lr){3-4}\cmidrule(l){5-6}
Training & Size & \shortstack{Familiar\\wording} & \shortstack{Held-out\\wording} & \shortstack{Familiar\\wording} & \shortstack{Held-out\\wording}\\
\midrule
Restated & 25M & 62.66 & 1.35 & 63.75 & 1.65\\
Ordered & 25M & 100.00 & 0.42 & 100.00 & 1.15\\
Faded & 25M & 100.00 & 0.68 & 100.00 & 1.68\\
Restated & 100M & 6.51 & 2.19 & -- & --\\
Ordered & 100M & 100.00 & 1.93 & 100.00 & 1.55\\
Faded & 100M & 67.60 & 1.41 & -- & --\\
\bottomrule
\end{tabularx}
\end{paperpanel}
\end{table}

The prespecified historical comparison gives familiar and held-out wiring equal weight. In familiar wording, 25M faded traces improve strict accuracy over restatements by 37.40 points (95\% paired seed CI $[16.07,58.73]$). The change in that advantage under rewording is $-38.26$ points ($[-60.75,-15.76]$). These are comparisons of complete training regimens. Replaying the ordered-trace checkpoints on the same panel shows that both 25M trace schedules improve on restatements in familiar wording. After rewording, both schedules score below 2\% on held-out synthetic wiring.

\paragraph{Prediction changes after rewiring}
On the historical panel, faded-trace checkpoints predict the same digit for both devices in 87.03\% of pairs, compared with 27.85\% after shuffling within template. The corresponding rates for restatements are 72.60\% and 29.65\%. Shuffling within wiring motif as well leaves excess agreement of 55.58 and 40.38 points, respectively. When the checkpoints predict different digits, both digits are correct in 13/249 faded-trace cases and 26/526 restated cases. These rates are close to the 5\% reference obtained by sampling two distinct digits uniformly. The reference assumes independence from the correct ordered pair and describes only the subset with different predictions.

Table~\ref{tab:fresh-pair-behavior} compares repeated predictions with the rate expected when the second digit is shuffled within seed, wording family, and wiring motif. This shuffle keeps the frequency of each digit intact. Appendix~\ref{app:original-followup} gives the calculation.

\begin{table}[tbp]
\begin{paperpanel}{\linewidth}
\bodytable
\setlength{\tabcolsep}{2.7pt}
\caption{Responses to rewiring under the eight new wording families. The shuffle column gives the expected same-digit rate. The final column is the percentage of pairs correct on both devices among pairs with different predicted digits.}\label{tab:fresh-pair-behavior}
\begin{tabularx}{\linewidth}{@{}Yrrr@{}}
\toprule
Checkpoint & \shortstack{Same digit\\(\%)} & \shortstack{After shuffle\\(\%)} & \shortstack{Both correct given\\different digits (\%)}\\
\midrule
\FreshPairBehaviorRows
\bottomrule
\end{tabularx}
\end{paperpanel}
\end{table}

Faded-trace checkpoints repeat a digit on 5,474 of 7,680 reworded pairs. They never repeat in familiar wording, and the matched shuffle gives a 31.33\% repeat rate. They solve 129 of the 2,206 pairs with different predictions. Every cohort repeats more often than expected from digit frequencies and solves only about 5\% of pairs with distinct predictions. Appendix~\ref{app:original-followup} links the calculation and the breakdown of the saved predictions.

\subsection{Recovery of rules and connections}
A frozen checkpoint correctly supplies all 200 entries in the primitive rule tables. An independent simulator uses those entries to solve every audited pair. When supplied the recovered tables, the checkpoint solves 0 of 512 pairs and predicts the same digits as when it receives an inapplicable table (Table~\ref{tab:rule-supply}). The rule queries establish recall of individual operations. The execution test additionally requires applying those operations in the order defined by the connections.

\begin{table}[tbp]
\begin{paperpanel}{\linewidth}
\bodytable
\caption{Execution with recovered rules on the same audited devices and pairs.}\label{tab:rule-supply}
\begin{tabularx}{\linewidth}{@{}Yrr@{}}
\toprule
Condition & Correct devices & Correct pairs\\
\midrule
Frozen model, unaided & 196/1,024 & 0/512\\
Frozen model, recovered rules & 205/1,024 & 0/512\\
Frozen model, inapplicable rules & 205/1,024 & 0/512\\
Simulator, recovered rules & 1,024/1,024 & 512/512\\
\bottomrule
\end{tabularx}
\end{paperpanel}
\end{table}

\paragraph{Direct recovery of the changed connection}
The primary hidden-state probe recovers the decisive source in 26.56\% of fresh renderings. The input-only and untrained baselines score 61.45\% and 32.06\%, and the audited parser scores 100\%. The hidden and input-only probes identify both sources in a pair in 2.08\% and 41.72\% of evaluations. Even in familiar wording, where the forward model solves every pair, the hidden probe reaches 24.53\%. The probe's poor familiar-wording performance limits what we can infer about source information lost under rewording. Its target is the source port, whereas the forward model predicts the output digit.

The ten-field diagnostic encounters a gap in label coverage. For the second input port of the second node, the fitting labels are $\{1,2,3\}$ and the test labels are $\{0,4\}$. Exact graph recovery is impossible for these closed-class readers even with ideal features. The separate probe of the first node's decisive port sees all four admissible labels during fitting. Rerendering the ten-field reader's predicted graphs yields 1.78\% strict execution accuracy. Appendix~\ref{app:original-followup} reports label coverage and scores by probing site.

\paragraph{Development results for the hidden-state edit}
The leading intervention produces 0 correct bidirectional switches in 128 development pairs at either scale. Target-source recovery is 27.34\% and 26.95\%, below the 65\% threshold. Every tested site and its corresponding sham and width controls yield zero strict switches. The protocol therefore stops at development for both scales, leaving no held-out estimate of the effect of the targeted port edit.

An earlier experiment transplanted the entire residual state at a child-value boundary. Under familiar wording and conditional on baseline competence, it changed 432 of 743 eligible outcomes, with zero changes in each of three controls. That result concerns a different intervention and subset of checkpoints (Appendix~\ref{app:storage}).

\subsection{Rewriting inputs to the original model}\label{sec:repair}
Rendering the verified graph in familiar wording restores 100\% strict accuracy on the same fresh pairs and frozen checkpoints. The learned aligner reaches 42.51\% and the matched exemplar rewrite reaches 38.24\%, a gain of $4.27\pp$ (95\% seed CI $[3.97,4.57]$, whole-pair CI $[3.06,5.51]$). Exact graph recovery is 39.10\% and 37.50\%, respectively. Both methods use the same development budget and preserve 100\% accuracy in familiar wording. The deterministic familiar-only rewrite recognizes none of the new grammars and scores 1.68\%.

\begin{figure}[tbp]
\begin{paperpanel}{\linewidth}
\centering
\begin{tikzpicture}[x=1pt,y=1pt,font=\small]
\foreach \x/\tick in {36/0,85/25,134/50,183/75,232/100} {
    \draw[rulegray,line width=.35pt] (\x,25)--(\x,141);
    \node[font=\scriptsize,text=papertext!84,anchor=north] at (\x,23) {\tick};
}
\foreach \y in {112,84,56} {\draw[rulegray,densely dotted] (9,\y)--(234,\y);}
\foreach \y/\family/\base/\repair in \AuthorRepairPlotData {
    \pgfmathsetmacro{\bx}{36 + 1.96*\base}
    \pgfmathsetmacro{\rx}{36 + 1.96*\repair}
    \node[font=\scriptsize,anchor=east] at (28,\y) {\family};
    \draw[rulegray,line width=.7pt] (\bx,{\y+1.3})--(\rx,{\y-1.3});
    \fill[traceblue] (\rx,{\y-1.4}) circle (1.9pt);
    \draw[restaterust,line width=.9pt] (\bx-2.6,{\y-1.2}) rectangle (\bx+2.6,{\y+4.0});
}
\node[font=\scriptsize,text=traceblue,fill=white,inner sep=1pt] at (124,138) {$1.46\!\to\!78.75$};
\node[font=\scriptsize,text=restaterust,fill=white,inner sep=1pt] at (183,81) {$100\!\to\!43.13$};
\node[font=\scriptsize] at (134,4) {Strict pair accuracy (\%)};
\draw[restaterust,line width=.9pt] (39,155) rectangle (44,160);
\node[anchor=west,font=\scriptsize] at (47,157.5) {Exemplar rewrite};
\fill[traceblue] (131,157.5) circle (1.9pt);
\node[anchor=west,font=\scriptsize] at (136,157.5) {Slot alignment};
\end{tikzpicture}
\caption{Rewriting effects by held-out family. Each row scores the same 160 device pairs with six 25M faded-trace checkpoints. A1F1 denotes the first wording family from authoring run 1. Both rewrites use the same number of labeled examples.}\label{fig:repair-families}
\end{paperpanel}
\end{figure}
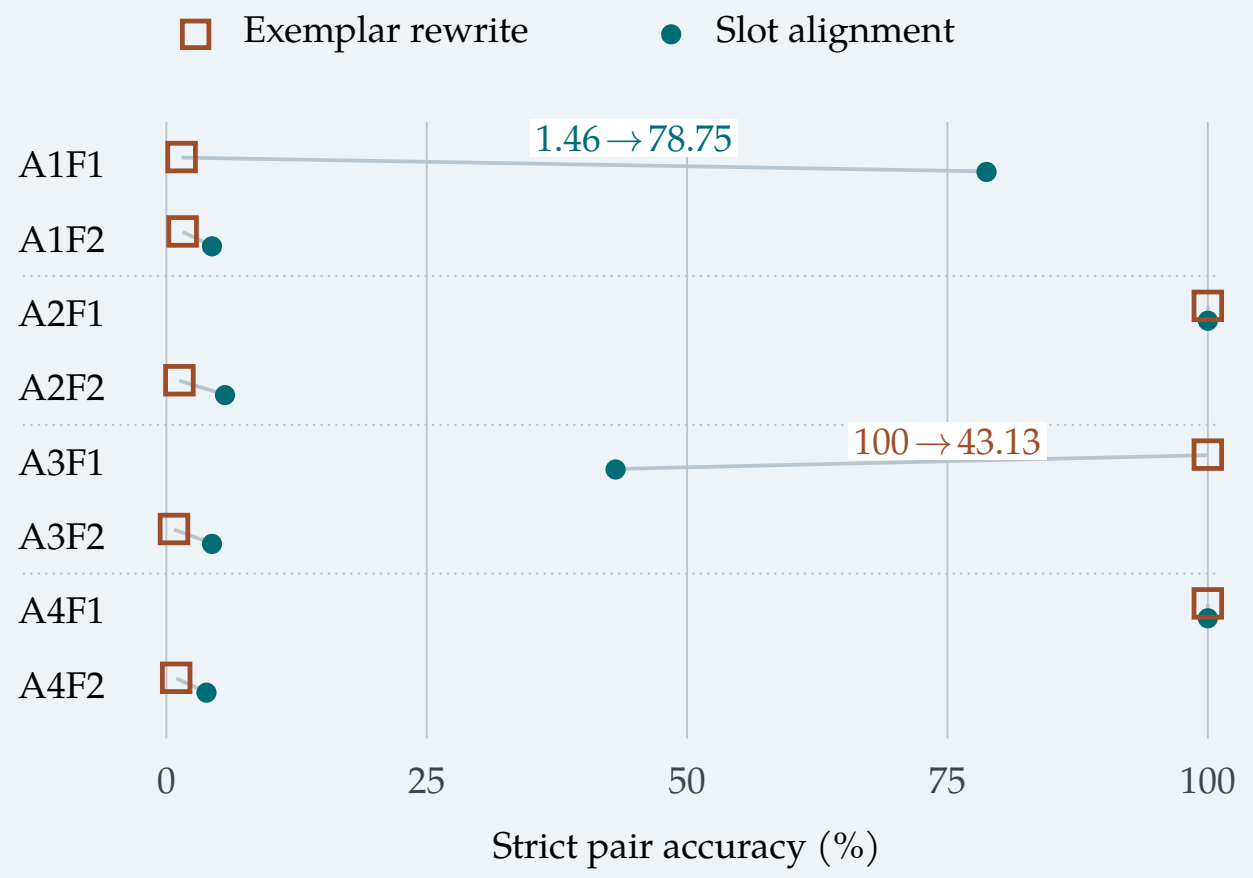

The aligner's mean gain falls short of the five-point target, and the loss for author A3 exceeds the prespecified tolerance. Figure~\ref{fig:repair-families} shows the variation across families. The aligner raises accuracy from 1.46\% to 78.75\% on A1F1 and lowers it from 100\% to 43.13\% on A3F1. Both methods reach 100\% on A2F1 and A4F1 and stay below 6\% on their companion families. The variation suggests that success depends on how well a rewriter handles individual syntactic patterns, even when mean exact graph recovery changes little. The verified-graph condition shows that a correct graph suffices when expressed in familiar wording. Because the model recomputes its contextual activations from that input, this result leaves the cause of the original failures unresolved.

Leaving out any one author keeps the original models below 2\% strict accuracy on the other three. The rewrite comparison is more sensitive to the tested families. Omitting A1 yields a mean loss of 7.66 points for the aligner relative to the exemplar, and omitting A3 yields a gain of 14.57 points. We hold the fitted weights fixed and reweight the families in both calculations. Appendix~\ref{app:original-followup} gives the complete omission results.

\subsection{A forward model supports late diagnosis}\label{sec:late-result}
On the familiar-wording panel, the 25M faded model solves every diagnosis group by ranking the candidate edits with frozen forward probabilities. Its fitted readout also reaches 100\% (Table~\ref{tab:fresh-diagnosis}). With both wiring and wording held out, the faded model's fitted readout scores 1.94\%, compared with 2.19\% using the full-input readout at 96 labels. The difference is $-0.24\pp$ (95\% paired seed CI $[-0.74,+0.25]$), whose upper bound falls below the registered practical margin of five points. Increasing the budget to 256 groups brings the faded readout to 2.01\% in this condition. The simulator solves all groups under both wordings.

\begin{table}[tbp]
\begin{paperpanel}{\linewidth}
\bodytable
\caption{Diagnosis group accuracy (\%) on held-out wiring at 25M. A group is correct when all three decisions are correct. Fitted readouts use 96 labels and the same weights for both wordings.}\label{tab:fresh-diagnosis}
\begin{tabularx}{\linewidth}{@{}Yrr@{}}
\toprule
Method & \shortstack{Familiar\\wording} & \shortstack{Held-out\\wording}\\
\midrule
Faded, fitted readout & 100.00 & 1.94\\
Restated, fitted readout & 76.98 & 1.60\\
Full-input readout & 2.08 & 2.19\\
Faded, probability ranking & 100.00 & 2.14\\
Restated, probability ranking & 78.96 & 1.51\\
Simulator & 100.00 & 100.00\\
\bottomrule
\end{tabularx}
\end{paperpanel}
\end{table}

Each candidate is correct once per group, so a fixed candidate preference cannot solve a group. On the familiar panel, executing each candidate and ranking the resulting probabilities suffices. The restatement model similarly reaches 78.96\% with probability ranking and 76.98\% with the fitted readout. The primary comparison keeps the readout fixed and holds out both wiring and wording. The familiar-wording comparison is secondary. Appendix~\ref{app:fresh-diagnosis} reports results for other feature sets and label budgets.

Scoring the remapped model in its trained digit convention raises familiar-wording diagnosis from 28.20\% to 100\% at 25M and from 19.56\% to 100\% at 100M. Scores on held-out wording are 2.42\% and 2.63\%, respectively. With the correction, the familiar-wording compound task and the disjoint 25M diagnosis panel also reach 100\% (Table~\ref{tab:remap-replay-full}).

Coherent training yields 100\% familiar-wording diagnosis at both scales. With disrupted outputs, accuracy is 4.01\% at 25M and 4.48\% at 100M. The disrupted models achieve about 20\% forward accuracy, while the coherent and remapped models achieve 100\% forward validation in their trained conventions. The diagnosis contrast therefore reflects a difference in learned forward skill as well as a difference in supervision.

\subsection{Late-query accuracy in twin worlds}\label{sec:twin-results}
With familiar queries, both learned systems score 50\% on ambiguous histories and 100\% on informative histories (Table~\ref{tab:twin-main}). When the histories are informative, rewording the query reduces device accuracy to 53.07\% and maze first-action accuracy to 45.96\%. The drops are $46.93\pp$ (95\% whole-pair CI $[45.16,48.70]$) and $54.04\pp$ ($[52.47,55.60]$), respectively. All six seeds make the same decisions. The device models solve 1,920 of 1,920 pairs in familiar wording and 4,968 of 11,520 pairs across the new wording families.

Supplying verified query fields restores both learned systems to 100\% with the same frozen states. Deterministic replay also reaches 100\% using the informative logs, public rules, and verified fields. The replay establishes that the recorded observations suffice to solve both tasks once the query is specified. The learned systems' decline under rewording measures their sensitivity to how that query is presented.

\begin{table}[tbp]
\begin{paperpanel}{\linewidth}
\bodytable
\caption{Twin-world accuracy per world (\%). The learned systems reuse their frozen states across query forms. Deterministic replay uses informative logs and verified query fields.}\label{tab:twin-main}
\begin{tabularx}{\linewidth}{@{}Yrr@{}}
\toprule
Evidence and query & \shortstack{Device\\output} & \shortstack{Maze first\\action}\\
\midrule
Ambiguous, familiar & 50.00 & 50.00\\
Informative, familiar & 100.00 & 100.00\\
Informative, reworded & 53.07 & 45.96\\
Informative, verified fields & 100.00 & 100.00\\
\midrule
Deterministic replay & 100.00 & 100.00\\
\bottomrule
\end{tabularx}
\end{paperpanel}
\end{table}

Replacing the decoded field with the corresponding field from the other twin changes the prediction to that twin's answer in both directions in all 1,920 device and 768 maze seed-by-pair evaluations. Rewriting the original value and making an eligible irrelevant edit both preserve 100\% accuracy. Restoring a masked field raises accuracy from 0\% to 100\% in devices and from 50\% to 100\% in mazes. The device reader abstains under the mask, and the maze planner treats the masked edge as closed. An edit to the hidden features read by the device decoder also switches the prediction in both directions. These interventions identify effects on the tested decoder and planner paths.

The device readout identifies the decisive port in 100\% of cases from hidden features alone, compared with 27.55\% from forward probabilities, 24.24\% from inputs, and 50.39\% from untrained features. For mazes, the trained hidden probe recovers 74.28\% of transitions, compared with 81.32\% using untrained features. The trained transition decoder nonetheless reconstructs every informative map. With those maps, the planner reaches every goal in an average of 4.78 steps. The empty-history planner succeeds in 33.53\% of cases at the same horizon and with the same local observations. The probe predicts a transition and the planner chooses an action, so comparing their scores cannot isolate reader error. Appendix~\ref{app:twin-followup} reports the wording breakdown, other readouts, observation baselines, and map serialization results.

\paragraph{Training a new query parser}
On fresh device queries and with the world learner fixed, the canonicalizer raises mean accuracy from 60.16\% to 67.19\%, an increase of $7.03\pp$ (95\% whole-pair CI $[3.44,10.94]$). One family improves substantially, and the other declines from 100.00\% to 34.38\%. The gain on held-out wiring alone is $4.06\pp$. Maze accuracy rises from 15.62\% to 99.87\%, an increase of $84.24\pp$ (95\% whole-pair CI $[81.38,87.37]$). Gains are large for both maze generators. The repair uses disjoint worlds and new wording from the same author. The original-device rewrite uses a separate dataset and baseline.

An incorrect parse can still produce the correct answer. On one wording family in the original twin-device test, answer accuracy is 20.47\% with no exact parses. For one maze family, first-action accuracy is 37.89\% with no exact parses. In the prospective maze repair, exact recovery rises from zero to 100\% for both families, and first-action accuracy reaches the verified-query score of 99.87\%. When we mask clause context, the augmentation control still scores 15.62\%. Because the world model stays fixed, these comparisons isolate the maze improvement from changing the parser. The device regression on one family shows that the learned mapping can still fail on new wording.

\subsection{First trajectories after a late goal}
With the same local observations at test time, planners that have a map from earlier exploration save about 3.6 steps on the first route in each maze family, counting failed routes at the step limit. Normalized path loss drops by 0.076 in depth-first mazes and 0.074 in frontier mazes. Success rises by 3.13 and 6.25 points, respectively (exact paired tests $p=.125$ and $p=.031$). Some of the savings come from shorter routes to goals that both planners reach. A passive map given the same log performs as well as the coherent map. The success gap narrows as the empty-map baseline observes new transitions after goal disclosure. Appendix~\ref{app:mazes} gives estimates by generator, objective, and interaction budget.

Among the 110 depth-first starts where both planners reach the goal, the coherent map saves 338 of the 467 total horizon-penalized steps, or 3.07 steps per jointly solved start. In frontier mazes, the 102 starts that both planners solve account for 176 of 457 steps saved, or 1.73 steps per start. A larger share of the frontier gain comes from starts where only one planner succeeds. This breakdown uses the observed outcomes and assigns 48 steps to every failure. The first-route gains occur before the planners update their maps. By 288 post-disclosure observations, the success advantage is zero in both families.

\Needspace{5\baselineskip}
\section{Discussion}\label{sec:discussion}
\subsection{What transfers to a later task}
The original models generalize to held-out wiring in familiar descriptions. Rewording the same devices reduces accuracy under both trace schedules. Scoring both outputs checks whether the models respond correctly to the wiring change. The twin experiments separate two reasons a later answer can fail. Changing one observation determines whether the history identifies the answer, while changing the query wording tests what the reader can do with the same frozen state.

In familiar wording, a frozen forward model also supports diagnosis by scoring the supplied candidate edits. The remapping control shows that the diagnosis scorer must interpret the probabilities using the output convention the model learned. A candidate-free diagnosis task would test whether the model can identify an edit without being given the corresponding graphs.

\subsection{What the interventions establish}
For the original models, presenting a verified graph in familiar wording restores correct execution on the same devices. The targeted hidden-state edit fails its development criteria, and the ten-field probe lacks fitting examples for the test labels at one port. The results leave open whether rewording impairs graph recovery, execution on a recovered graph, or both. A direct test would require a readout that works in familiar wording and covers the decisive labels.

\subsection{Scope and generalization}
The original-model comparison holds vocabulary, the answer cue, and graph roles fixed. Its eight new wording families come from four AI authoring runs. The intervals capture variation across seeds or pairs for those families. Generalization to human paraphrases, open vocabulary, longer graphs, and pretrained large models is a separate empirical question. The accuracy and agreement rates also depend on how we construct the panels. Every rewire changes the reference answer, and the twin pairs are balanced.

The twin systems use public rules or geometry, separate query readers, and known evidence ceilings. The learned maze system receives simulator transition supervision, while the explicit-map experiment stores observed transitions directly. Both defer the goal until after acquisition. In the separate rulemaking feasibility study, a training-prevalence baseline has lower response-forecasting loss than the evidence menus. Appendix~\ref{app:dockets} describes the time-valid cohort, limited source audit, and retention results \citep{spangher2026}.

\section{Future Work}\label{sec:future-work}
\paragraph{Semantic closure}
We propose testing whether a device representation gives the same answers across equivalent descriptions and agrees with the simulator after a valid edit. We call this property \emph{semantic closure} for a specified family of queries and edits introduced after acquisition. Attention can route observations to relevant positions \citep{vaswani2017}. We hypothesize that binding those observations to persistent entities and relations makes the resulting state easier to use in later tasks.

Let $s$ be a world, $Z$ the state acquired from its observations, and $F_q(s)$ the simulator's answer to query $q$. For a valid edit $\tau$, we would test whether
\[
       D_q\!\left(\widehat{\tau}(Z)\right) = F_q\!\left(\tau(s)\right).
\]
Here $D_q$ is the reader and $\widehat{\tau}$ is the corresponding latent edit. The test would use audited rewordings and compositions of edits on cases where the observations identify the answer.

Exact prediction during training can coexist with loss of information that a later task needs. Appendix~\ref{app:semantic-closure} distinguishes limits of the observations, the frozen state, and the reader.

\paragraph{Disentangling architecture and supervision}
One candidate architecture uses an attention encoder to bind observations to entity and port roles and retains a relational state across episodes. Each new query initializes a workspace from the frozen state and uses it for iterative computation. We ask whether this structure helps the model learn to reuse information with limited data and computation. Standard Transformers can express a broad class of sequence computations \citep{yun2020}.

We would train a standard Transformer and a semantic-state model with predictive supervision, then repeat the comparison with an added semantic-consistency objective. Within each objective, both architectures would receive the same examples and annotations at comparable training cost. After freezing the world models, we would test execution, candidate-free diagnosis, and interventions on new wiring and wording. We would match label and inference budgets and compare strict pair accuracy, the effect of selective latent edits, and the resources needed to reach a target accuracy. If a standard Transformer matches the structured model under these conditions, the result would weaken the architectural hypothesis. Appendix~\ref{app:semantic-closure} specifies the controls and predictions.

\section{Conclusion}\label{sec:conclusion}
Rewording sharply reduces the accuracy with which the original device models execute the same graphs. In the twin-world experiments, supplying verified query fields restores performance with the state held fixed, and deterministic replay shows that the informative logs suffice once the query is specified. These results separate what the observations make possible from what the learned systems can do with a query in unfamiliar wording.

\paragraph{Data and code}
Appendix~\ref{app:integrated-data} links to the data, code, and replay instructions.

\pdfbookmark[0]{Acknowledgments}{acknowledgments}
\section*{Acknowledgments}

I thank Alex Spangher of Stanford University for the latent-learning idea that helped motivate this study. His proposal asks what language models and agents learn before they receive a reward and how they can use that information when a later signal arrives. He describes the idea in his \href{https://www.alexander-spangher.com/wishlist.html}{research wishlist}.

\Needspace{6\baselineskip}
\subsection*{Use of AI tools}
I used OpenAI tools to write research code and to draft and revise this preprint. I take sole responsibility for its intellectual contributions, scientific claims, and conclusions.

\onecolumn
\renewcommand{\sectionlinks}{\hyperref[app:guide]{\textbf{Appendix}}}
\appendix
\renewcommand{\thefigure}{S\arabic{figure}}
\renewcommand{\thetable}{S\arabic{table}}
\renewcommand{\theequation}{S\arabic{equation}}
\renewcommand{\theHfigure}{appendix.\arabic{figure}}
\renewcommand{\theHtable}{appendix.\arabic{table}}
\renewcommand{\theHequation}{appendix.\arabic{equation}}
\setcounter{figure}{0}
\setcounter{table}{0}
\setcounter{equation}{0}
\phantomsection\label{app:guide}
\pdfbookmark[0]{Appendix}{app-start}
\section*{Appendix}
\noindent\textbf{Guide to the appendix.}
Start with the \hyperref[app:original-followup]{rewording tests on the original device models},
the \hyperref[app:twin-followup]{twin-world controls}, and the
\hyperref[app:historical-merged]{ordered-trace and diagnosis checks}.
For evaluation details, see the \hyperref[app:prompts]{scored prompts} and
\hyperref[app:trace-schedule]{training schedules}.
Appendix~\ref{app:integrated-data} links to the saved predictions, protocols, and replay instructions.

\section{Original-Model Wording, Recovery, and Repair}\label{app:original-followup}
\subsection{Wording families and uncertainty}
Four independent AI authoring runs produced A1--A4, two families per run. A fifth run, D1, produced the development families. The authors received a common brief and tokenizer vocabulary and had no access to scores or one another's submissions. Three test authors each revised one out-of-vocabulary literal before scoring. The audit checks forward and inverse graph roles, clause ends, positions before the answer, and exact answer cues. The model receives the prompts without annotation markup. The archive contains the scoring cases, motifs, author inputs, rendering checks, and selection protocol.

\begin{center}
\begin{paperpanel}{.98\linewidth}
\appendixtable
\captionof{table}{Fresh 25M faded-trace result by family and author. Strict, device and identical-answer rates are percentages. Drops from familiar wording and intervals are percentage points. The panel has 160 pairs per seed with six seeds per family.}\label{tab:author-replication-full}
\begin{tabularx}{\linewidth}{@{}Yrrrrcc@{}}
\toprule
Rendering & Strict & Device & Identical & Drop & 95\% seed CI & 95\% pair CI\\
\midrule
\AuthorReplicationRows
\bottomrule
\end{tabularx}
\end{paperpanel}
\end{center}

The intervals condition on the tested wording families. The paired Student intervals describe variation across seeds and can extend past the endpoints of the metric. The case bootstrap resamples device pairs within each wiring motif and keeps all descriptions of a pair together. The archived 25M faded and ordered scores also replay on the original panel. Results for secondary cohorts, marginal frequencies, shuffled references, individual seeds, and author omissions are in \artifact{metrics/independent_author_replication.csv} and \artifact{metrics/independent_author_by_seed.csv}.

\paragraph{Pair response analysis}
For a checkpoint, wording family, and motif, let $L_d$ and $R_d$ count digit $d$ on the first and second device of $n$ pairs. After shuffling the second predictions, the expected agreement rate is $\sum_{d=0}^4 L_d R_d/n^2$. We use the registered equal weighting of authors. To construct Table~\ref{tab:fresh-pair-behavior}, we join the saved predictions by pair ID, wording family, and checkpoint, using the order in the panel manifest. We then measure same-digit agreement and strict accuracy among pairs with distinct predictions. The reference permutes second predictions within motif. The released analysis also uses a different shuffle that permutes reference digit pairs and scores strict accuracy. The root of the attached follow-up tables contains \artifact{fresh-pair-behavior.csv} for all nine renderings and 24 checkpoints, with tie counts, counts for zero, one, and two correct answers, and expected same-digit counts by seed and family.

\subsection{Port readout and intervention development}
All learned probes use 128 fitting groups, or 256 labeled devices in 768 rendered prompts. We match feature width and multinomial readout capacity. Device and rendering IDs link the probe predictions to the original output digits.

\begin{center}
\begin{paperpanel}{.98\linewidth}
\appendixtable
\captionof{table}{Decisive-source recovery and its agreement with forward accuracy in the original 25M faded model. Source recovery columns give percentages. The discordant counts sum over checkpoint--device evaluations.}\label{tab:port-joint-full}
\begin{tabularx}{\linewidth}{@{}Yrrrr@{}}
\toprule
Wording and input to probe & \shortstack{Correct\\source} & \shortstack{Both sources\\correct} & \shortstack{Source correct,\\digit wrong} & \shortstack{Source wrong,\\digit correct}\\
\midrule
Familiar, frozen hidden & 24.53 & 6.67 & 0 / 1,920 & 1,449 / 1,920\\
New, frozen hidden & 26.56 & 2.08 & 3,245 / 15,360 & 2,305 / 15,360\\
New, matched input & 61.45 & 41.72 & 7,471 / 15,360 & 1,173 / 15,360\\
New, untrained hidden & 32.06 & 6.48 & 3,911 / 15,360 & 2,126 / 15,360\\
New, frequency & 25.31 & 0.00 & 3,117 / 15,360 & 2,369 / 15,360\\
New, audited parser & 100.00 & 100.00 & 12,220 / 15,360 & 0 / 15,360\\
\bottomrule
\end{tabularx}
\end{paperpanel}
\end{center}

For each checkpoint, we score 320 devices, each with one familiar and eight unfamiliar renderings. The audited parser provides a reference for the graph specified by each input. The electronic tables also report scores at the common pre-answer site, by family, and on the subset with two incorrect unpatched answers.

For both models, the best development site is the end of the clause describing the rewired input. It follows block index 4 in the 25M faded model and block index 12 in the 100M ordered model. Each produces 0/128 strict switches in development and performs no better than the sham or width-matched control. The probe reads out the intended source after the edit in 27.34\% and 26.95\% of cases, respectively. Accuracy on other ports and on the control pairs stays at 100\%. No site meets the development criteria, so the protocol stops before evaluating the edit on held-out cases. The full release includes the identity, irrelevant-site, same-source, width-matched, within-swap, same-site undo, and foil controls.

\subsection{Full-graph recovery from the hidden state}
We fit ten readers to features from the full prompt prefix at the prespecified depth. Each reader predicts one graph field, for a total of four source values, two operations, and four input sources. We render the reconstructed graph in familiar wording. On the eight unfamiliar families, exact recovery is 0\% and strict execution reaches 1.78\%. For the second input of the second node, the 256 fitting devices have 128 labels of 1, 64 of 2, and 64 of 3. The 320 test devices have 80 labels of 0 and 240 of 4. Because neither test label for that port occurs in the fitting set, the combined reader cannot recover an exact graph on any test case. The scores include readers that reached the optimizer's iteration limit. The verified-graph condition reaches 100\% for graph recovery and execution. The separate probe of the first node's decisive source sees all four classes during fitting (Table~\ref{tab:port-joint-full}).

\subsection{Family-level input repair}
On the unfamiliar families, the deterministic rewrite matches the original execution scores and recovers no exact graphs. Supplying verified graphs yields 100\% execution and exact recovery in every family. The learned aligner gains 4.27 points over the exemplar baseline with equal weighting across authors (95\% seed CI $[3.97,4.57]$, pair CI $[3.06,5.51]$). Both rewrites meet the familiar-wording criterion. The learned aligner's loss on author A3 exceeds the prespecified tolerance.

\begin{center}
\begin{paperpanel}{.98\linewidth}
\appendixtable
\captionof{table}{Execution and exact graph recovery after input rewriting by family. Scores are percentages. The final column is the learned minus exemplar strict-pair difference in points.}\label{tab:original-repair-full}
\begin{tabularx}{\linewidth}{@{}Yrrrrrr@{}}
\toprule
& \multicolumn{3}{c}{Strict execution} & \multicolumn{2}{c}{Exact graph} & \\
\cmidrule(lr){2-4}\cmidrule(lr){5-6}
Rendering & Direct & Exemplar & Learned & Exemplar & Learned & Gain\\
\midrule
\AuthorRepairRows
\bottomrule
\end{tabularx}
\end{paperpanel}
\end{center}

For 2,880 prompts, the evaluation workers averaged 1.98 seconds of parser CPU time for the learned method and 2.52 seconds for the exemplar baseline. Each uses one original-model pass per prompt and receives no labels at deployment. The compute ledger records feature extraction, fitting, and inference. The original archive contains raw predictions, case outcomes, context, and seed-specific intervals.

\begin{center}
\begin{paperpanel}{.94\linewidth}
\appendixtable
\captionof{table}{Descriptive author-omission analysis, giving equal weight to the three remaining authors. Scores are strict accuracy percentages. Gain is in percentage points.}\label{tab:author-repair-omission}
\begin{tabularx}{\linewidth}{@{}Yrrr@{}}
\toprule
Author omitted & Exemplar rewrite & Learned rewrite & Gain\\
\midrule
\AuthorRepairOmissionRows
\bottomrule
\end{tabularx}
\end{paperpanel}
\end{center}

\section{Twin-World Evidence, Interventions, and Repair}\label{app:twin-followup}
\subsection{Observation and query controls}
The test worlds are disjoint from training, development, and readout fitting. Ambiguous twins receive byte-for-byte identical observation logs and the same question. The correct answer differs between the two worlds. In the informative condition, we replace one record. Device transcripts retain their exact byte length. Maze transcripts retain the action histogram, number of integer records, and vocabulary. Variable-width identifiers change JSON length by up to two bytes, and 131 of 256 maze worlds have the same length in both conditions. The learned systems reach the 50\% ambiguous ceiling and the 100\% informative ceiling with familiar wording. Deterministic replay reaches the same ceilings with verified query fields.

\begin{center}
\begin{paperpanel}{.94\linewidth}
\appendixtable
\captionof{table}{Per-family wording results on informative observations. Accuracy is member-level. Drop intervals are 95\% whole-pair bootstrap intervals in percentage points, pairing against 100\% familiar accuracy.}\label{tab:twin-families}
\begin{tabularx}{\linewidth}{@{}Yrcrc@{}}
\toprule
& \multicolumn{2}{c}{Devices} & \multicolumn{2}{c}{Mazes}\\
\cmidrule(lr){2-3}\cmidrule(l){4-5}
Wording family & Accuracy (\%) & Drop CI & Accuracy (\%) & Drop CI\\
\midrule
\TwinFamilyRows
\bottomrule
\end{tabularx}
\end{paperpanel}
\end{center}

Rewording reduces device accuracy by 46.15 points on familiar motifs and 47.71 points on held-out motifs. The corresponding declines for depth-first and Kruskal mazes are 54.43 and 53.65 points, a difference of 0.78 points (whole-pair interval $[-2.34,3.91]$). One writer produced the six families separately. Two wording families preserve every pair in each domain. They are Test B and Test E for devices and Test C and Test D for mazes. The metrics report contrasts by family and stratum, including estimates after omitting each family. In familiar wording, the systems answer both the factual and edited queries correctly for every informative device case and all 834 maze member-by-seed cases where changing the goal changes the reference action.

\subsection{Secondary readouts and directional edits}
The frozen-feature probes use matched fitting groups, with 64 labels at the 32-group budget. The device probe names a source directly, without supplied candidate graphs. The maze probe predicts the destination of a specific transition. A separate avoidance task uses the decoded map.

For the primary tasks, replacing a field with the other twin's field switches the answer in both directions. The sham writes back the original value. In 262 of the 320 device pairs, the irrelevant edit changes a setting that the numeric query does not use. The separate source-naming check leaves the graph intact. We edit a maze edge as an irrelevant control only if it is irrelevant to both the reader and the oracle. Masking leads the source reader to abstain and the maze planner to treat the edge as closed.

\begin{center}
\begin{paperpanel}{.94\linewidth}
\appendixtable
\captionof{table}{Decisive field accuracy (\%) for 32-group readouts. All scores use informative observations and the test worlds.}\label{tab:twin-probes-full}
\begin{tabularx}{\linewidth}{@{}Yrrrrrr@{}}
\toprule
Field & Probability & Hidden & Combined & Input & Untrained & Majority\\
\midrule
Device ordered source & 27.55 & 100.00 & 100.00 & 24.24 & 50.39 & 25.00\\
Maze destination & 19.66 & 74.28 & 37.96 & 11.13 & 81.32 & 7.68\\
\bottomrule
\end{tabularx}
\end{paperpanel}
\end{center}

The device decoder infers the graph from a fixed bank of 36 legal numeric inputs. The raw-log replay checks four candidate sources against eight observed records. The deterministic maze decoder evaluates 64 state-action hypotheses and combines the predictions using the known grid geometry. With informative observations, the learned maze decoder reconstructs every scored map. The transition probe and the planner have different targets, so the difference between their scores provides no bound on the planner's excess risk. The electronic supplement reports scores at zero, 8, and 32 fitting groups, calibration, probe and graph contrasts, and routes. The full release also includes the prediction shards.

\begin{center}
\begin{paperpanel}{.94\linewidth}
\appendixtable
\captionof{table}{Supplemental first-action replay of the learned maze model. Each column aggregates 1,536 seed--member evaluations.}\label{tab:maze-serialization-full}
\begin{tabularx}{\linewidth}{@{}Yrrrr@{}}
\toprule
& \multicolumn{2}{c}{Ambiguous} & \multicolumn{2}{c}{Informative}\\
\cmidrule(lr){2-3}\cmidrule(l){4-5}
Mode & Action & Exact map & Action & Exact map\\
\midrule
Trained transition decoder & 768 & 768 & 1,536 & 1,536\\
Model-derived map as input & 768 & 768 & 1,536 & 1,536\\
Oracle map as input & 1,536 & 1,536 & 1,536 & 1,536\\
Untrained transition decoder & 193 & 0 & 188 & 0\\
\bottomrule
\end{tabularx}
\end{paperpanel}
\end{center}

The supplemental replay represents each complete map as 48 ordinary transition records. The record sequence from the oracle map includes the missing edge, allowing accuracy above the ceiling imposed by ambiguous histories. The record sequence from the learned map stays at that ceiling. The untrained control receives the original transcripts. Every condition uses the same planner.

\subsection{Prospective query repair and compute}
The prospective repair uses 160 fresh device pairs and 64 fresh maze pairs, with two new wording families per domain. The parser trained on familiar wording and the new parser receive the same number of labeled query examples. The ablation keeps the augmented examples but masks the surrounding clause text. In familiar wording, accuracy is 100\% for devices and 99.87\% for mazes with either interface. Device repair gains 4.06 points on held-out motifs (95\% whole-pair CI $[-1.25,9.38]$) and 10.00 points on familiar motifs ($[4.38,15.31]$).

\begin{center}
\begin{paperpanel}{.98\linewidth}
\appendixtable
\captionof{table}{Member accuracy (\%) in the prospective twin-world repair. Gain is repair minus direct, in points, with the whole-pair 95\% interval.}\label{tab:twin-repair-full}
\begin{tabularx}{\linewidth}{@{}lYrrrrc@{}}
\toprule
Domain & Wording & Direct & Ablation & Repair & Gain & 95\% pair CI\\
\midrule
\TwinRepairRows
\bottomrule
\end{tabularx}
\end{paperpanel}
\end{center}

The H100 receipts record 55.91 seconds for four pilot training jobs, 26.29 seconds for two device qualification jobs, and 6.96 seconds for four pilot scoring jobs. Confirmation takes 145.83 seconds across 12 training jobs and 171.32 seconds across 12 scoring jobs, including repair. Six supplemental maze calls take 2.46 seconds. These measurements exclude startup, queuing, and transfers. Historical jobs retain their call IDs. The final evaluation retains every case and seed.

\Needspace{8\baselineskip}
\section{Ordered-Trace Replay and Convention-Corrected Diagnosis}\label{app:historical-merged}
\subsection{Ordered-trace replay on the original panel}
The ordered-trace replay extends the crossed execution test in Appendix~\ref{app:new-execution}. We score the saved checkpoints with the original prompts and strict five-way evaluator. Table~\ref{tab:ordered-replay-full} places the replay scores beside the earlier restated and faded scores. With the panels and scoring fixed, the comparison measures the training regimens at matched trace exposure and conditions on the tested checkpoint and wording families.

\begin{center}
\begin{paperpanel}{.94\linewidth}
\appendixtable
\captionof{table}{Historical strict pair accuracy (\%) with the ordered-trace arm included. Each row uses 320 rewiring pairs per checkpoint and six seeds per training arm. Wiring labels refer to motif exposure during training.}\label{tab:ordered-replay-full}
\begin{tabularx}{\linewidth}{@{}Yrllrrr@{}}
\toprule
Environment & Size & Wiring & Wording & Restated & Ordered & Faded\\
\midrule
\OrderedReplayRows
\bottomrule
\end{tabularx}
\end{paperpanel}
\end{center}

At both synthetic scales, the ordered-trace checkpoints solve every familiar pair and score near the floor on unfamiliar descriptions. In the authored-text environment, the contrast varies with scale and wording. The electronic supplement provides the six ordered-checkpoint scores for each row and the earlier comparison results in \artifact{stage-0/ordered_by_seed.csv} and \artifact{stage-0/controls.json}.

\Needspace{8\baselineskip}
\subsection{Correcting the trained output convention}
The remapped arm encodes native answer $y$ as model digit $j=(y+1)\bmod5$. The corrected analysis uses the probability at $j$ and refits the readout with those probabilities. Candidate labels and held-out strings stay the same. The coherent and disrupted arms use the native index. The table pairs the original results from Appendix~\ref{app:structural} with the corrected results.

\begin{center}
\begin{paperpanel}{.94\linewidth}
\appendixtable
\captionof{table}{Strict grouped late-task accuracy (\%) in the remapped arm at 32 fitting groups. There are four trained seeds per size. Original scores use the native index. Corrected scores use the trained convention.}\label{tab:remap-replay-full}
\begin{tabularx}{\linewidth}{@{}rYlrrrr@{}}
\toprule
& & & \multicolumn{2}{c}{Familiar wording} & \multicolumn{2}{c}{Unfamiliar wording}\\
\cmidrule(lr){4-5}\cmidrule(l){6-7}
Size & Objective & Panel & Original & Corrected & Original & Corrected\\
\midrule
\CorrectedRemapRows
\bottomrule
\end{tabularx}
\end{paperpanel}
\end{center}

The correction removes the familiar-wording deficit on all five panels. Accuracy remains low under unfamiliar wording, where the effect of the correction varies by scale and task. The full release contains the original and corrected predictions and the per-seed scores. The electronic supplement also includes protocols and run receipts for both scales.

\Needspace{8\baselineskip}
\section{Execution Replay and Pair Responses}\label{app:new-execution}
We verify that the replay uses the original checkpoints, panels, and scorer. Running it at the \href{\crossedtree}{pinned GitHub revision} reproduces the archived cell scores. Table~\ref{tab:template-cells-new} breaks those predictions down by template for the synthetic 25M checkpoints on unfamiliar wiring. Each row uses 80 pairs per checkpoint. Within each arm and row, both wording conditions score the same devices. Cases can differ across rows.

\begin{center}
\begin{paperpanel}{.94\linewidth}
\appendixtable
\captionof{table}{Strict pair accuracy (\%) by paired template family. Six checkpoints per training arm.}\label{tab:template-cells-new}
\begin{tabularx}{\linewidth}{@{}YYrrrr@{}}
\toprule
&&\multicolumn{2}{c}{Restatements}&\multicolumn{2}{c}{Faded traces}\\
\cmidrule(lr){3-4}\cmidrule(l){5-6}
Familiar template & Held-out template & Familiar & Held out & Familiar & Held out\\
\midrule
\ExecutionRows
\bottomrule
\end{tabularx}
\end{paperpanel}
\end{center}

The replay preserves the two original arms and their evaluation panel. We also verify the archived ordered-trace checkpoints and report their scores on this same panel in Appendix~\ref{app:historical-merged}. The ordered-source probe uses the later, fresh panel in Appendix~\ref{app:original-followup}. Appendix~\ref{app:round-two} gives the earlier ordered-trace scores.

\par\medskip\noindent
\begin{paperpanel}{\linewidth}\centering\small
\captionof{table}{\textbf{Individual-device accuracy falls along with strict pair accuracy.} Each row covers 320 held-out wiring pairs per checkpoint across six 25M synthetic checkpoints. Identical predictions can occur in the exactly-one or neither category.}
\label{tab:pair-breakdown}
\setlength{\tabcolsep}{5pt}\renewcommand{\arraystretch}{1.17}
\begin{tabularx}{\linewidth}{@{}Yl@{\hspace{12pt}}rrr@{\hspace{15pt}}r@{\hspace{15pt}}r@{}}
\toprule
& & \multicolumn{3}{c}{\textbf{Pair correctness}} & &\\
\cmidrule(lr){3-5}
Training arm & Templates & Both & Exactly one & Neither & \shortstack[r]{Identical\\predictions} & \shortstack[r]{Per-device\\accuracy}\\
\midrule
Restatements & Familiar & 62.66\% & 32.24\% & 5.10\% & 8.59\% & 78.78\%\\
Restatements & Held-out & 1.35\% & 37.03\% & 61.61\% & 72.60\% & 19.87\%\\
\addlinespace[2pt]
Faded traces & Familiar & 100.00\% & 0.00\% & 0.00\% & 0.00\% & 100.00\%\\
Faded traces & Held-out & 0.68\% & 38.70\% & 60.62\% & 87.03\% & 20.03\%\\
\bottomrule
\end{tabularx}
\end{paperpanel}\par\medskip

\noindent\begin{paperpanel}{\linewidth}\centering
\resizebox{\linewidth}{!}{\begin{tikzpicture}[x=1pt,y=1.67pt,font=\small,
  faded/.style={traceblue,line width=1.45pt},
  restated/.style={restaterust,line width=1.4pt,densely dashed}]
\path[use as bounding box] (0,-48) rectangle (512,76);
\node[anchor=west,text=prussianblue,font=\small\bfseries] at (0,74) {Excess identical-answer agreement (pp)};
\foreach \x/\heading/\aleft/\aright/\eleft/\eright in
{54/Template pairing/-11.31/42.95/-19.39/59.18,306/Template pairing and wiring motif/-10.96/40.38/-18.48/55.58}{
  \begin{scope}[shift={(\x,0)}]
  \node[anchor=west,text=prussianblue,font=\small\bfseries] at (0,65) {\heading};
  \foreach \v in {-20,20,40,60}{\draw[rulegray,line width=.35pt] (0,\v)--(204,\v);}
  \draw[papertext!65,line width=.8pt] (0,0)--(204,0);
  \draw[papertext!60,line width=.5pt] (0,-25)--(0,60);
  \draw[faded] (54,\eleft)--(144,\eright);
  \draw[restated] (54,\aleft)--(144,\aright);
  \foreach \a/\b in {54/\eleft,144/\eright}{\fill[traceblue] (\a,\b) circle[radius=2.5pt];}
  \foreach \a/\b in {54/\aleft,144/\aright}{\node[fill=restaterust,inner sep=1.85pt] at (\a,\b) {};}
  \node[text=restaterust,anchor=east,font=\footnotesize\bfseries] at (49,\aleft) {$\aleft$};
  \node[text=traceblue,anchor=east,font=\footnotesize\bfseries] at (49,\eleft) {$\eleft$};
  \node[text=restaterust,anchor=west,font=\footnotesize\bfseries] at (148,\aright) {$+\aright$};
  \node[text=traceblue,anchor=west,font=\footnotesize\bfseries] at (148,\eright) {$+\eright$};
  \node[anchor=north,align=center] at (54,-26) {Familiar\\templates};
  \node[anchor=north,align=center] at (144,-26) {Held-out\\templates};
  \end{scope}
}
\foreach \v in {-20,0,20,40,60}{\node[anchor=east,text=papertext!85] at (49,\v) {$\v$};}
\draw[faded] (156,-43)--(175,-43);
\fill[traceblue] (165.5,-43) circle[radius=2.1pt];
\node[anchor=west,text=traceblue,font=\footnotesize\bfseries] at (177,-43) {Faded traces};
\draw[restated] (261,-43)--(280,-43);
\node[fill=restaterust,inner sep=1.6pt] at (270.5,-43) {};
\node[anchor=west,text=restaterust,font=\footnotesize\bfseries] at (282,-43) {Restatements};
\end{tikzpicture}}

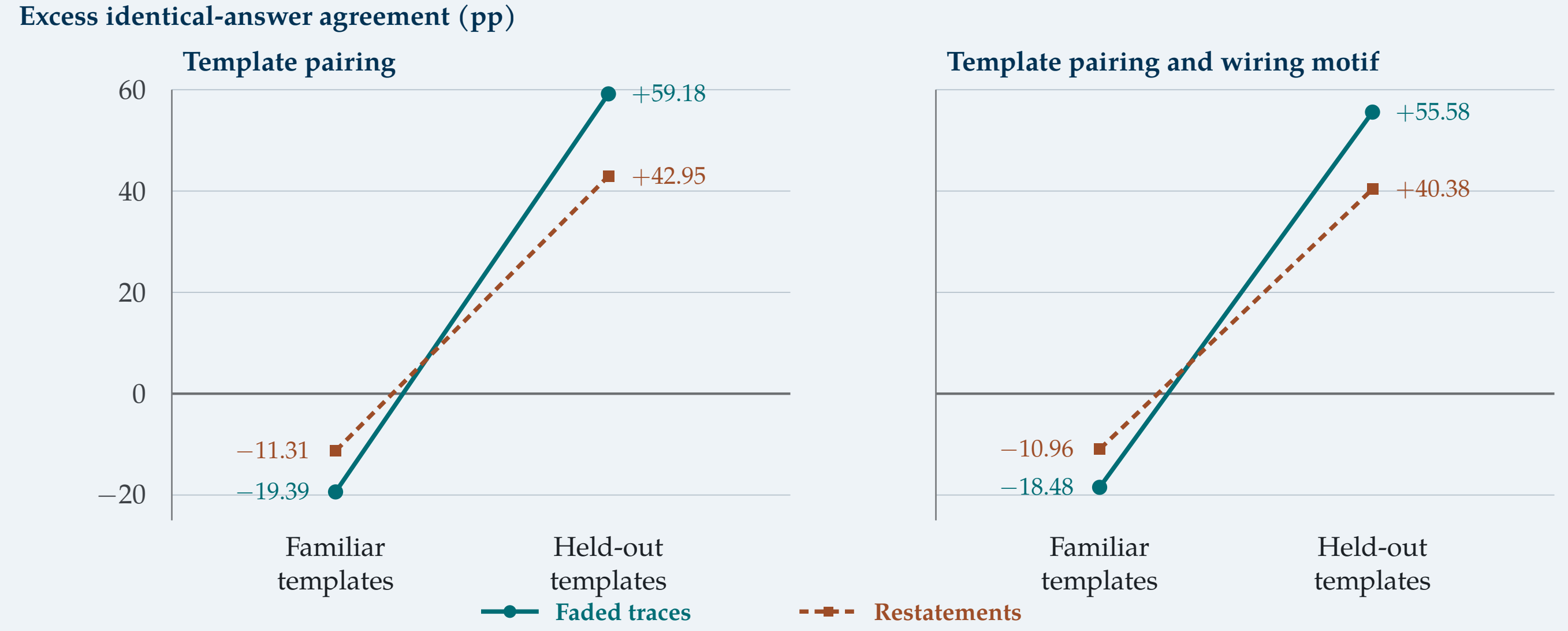
\captionof{figure}{\textbf{Agreement moves from below to above the shuffle expectation under held-out templates.} Excess is observed minus expected agreement in percentage points. Negative values mean fewer identical predictions than expected after shuffling. Both exploratory panels use 320 held-out wiring pairs per checkpoint across six checkpoints per arm.}
\label{fig:main-agreement}
\end{paperpanel}

\medskip

Among the pairs on which the predicted digits differ, both answers are correct in 5.22\% of faded-trace cases and 4.94\% of restatement cases. Each arm contributes 1,920 checkpoint--pair outcomes before conditioning. This comparison shows how often a change in the prediction tracks the rewiring correctly. The motif-matched shuffle keeps coarse wiring structure intact while breaking the exact pairing. Appendix~\ref{app:repetition} gives counts by checkpoint and both shuffle references.

\section{Fresh Crossed Diagnosis}\label{app:fresh-diagnosis}
\subsection{Protocol and data separation}
The final protocol reserves two test panels of 320 groups each. One uses wiring motifs from training and the other uses held-out motifs. We draw fitting examples from 320 development groups and tune regularization on a separate 80-group development set. Each of the six saved 25M seed pairs uses the same three fitting draws, and we apply the fitted weights to both wording conditions. The probability-ranking rule and simulator require no diagnosis labels. Final and replication configurations are disjoint. The reserved Stage~2 replication panels are unscored, and the matched-exposure study uses independent diagnosis panels.

We select the full-input comparator before final scoring. It uses parsed graph and text features with the same fitting budget and regularization grid. Every case has three edited device descriptions and one simulator answer. Each candidate position is correct exactly once per group. The simulator solves every group in both wordings. The prespecified comparison uses 32 fitting groups (96 labels per draw) with both wiring and wording held out. The label budget and connection-edit task differ from the earlier readouts in Appendix~\ref{app:round-two}.

\begin{center}
\begin{paperpanel}{\linewidth}
\appendixtable
\captionof{table}{Diagnosis with held-out wiring. Each cell gives familiar / held-out wording accuracy (\%). Columns count fitting groups of three cases.}\label{tab:diagnosis-all-unknown}
\begin{tabularx}{\linewidth}{@{}Yrrrrr@{}}
\toprule
Method & 0 & 8 & 32 & 128 & 256\\
\midrule
\UnfamiliarDiagnosisRows
\bottomrule
\end{tabularx}
\end{paperpanel}
\end{center}

\begin{center}
\begin{paperpanel}{\linewidth}
\appendixtable
\captionof{table}{Diagnosis with familiar wiring. Cells give familiar / held-out wording accuracy (\%).}\label{tab:diagnosis-all-familiar}
\begin{tabularx}{\linewidth}{@{}Yrrrrr@{}}
\toprule
Method & 0 & 8 & 32 & 128 & 256\\
\midrule
\FamiliarDiagnosisRows
\bottomrule
\end{tabularx}
\end{paperpanel}
\end{center}

\subsection{Paired estimates at the primary fitting budget}
On held-out wiring, the faded-minus-full-input difference is $+97.92\pp$ in familiar wording and $-0.24\pp$ in unfamiliar wording. The change in that contrast is $-98.16\pp$ (95\% paired seed interval $[-98.65,-97.67]$). The familiar-wording difference is the same for all six checkpoints on the fixed groups, giving a point interval across seeds. On familiar wiring, the gaps are $+96.56\pp$ and $-0.57\pp$ ($[-1.85,+0.71]$), with a wording interaction of $-97.14\pp$ ($[-98.41,-95.86]$). The released scores let readers compare per-case and strict group accuracy at each label budget. Inference across training runs uses the seed as the unit.

\begin{center}
\begin{paperpanel}{.86\linewidth}
\centering\includegraphics[width=\linewidth]{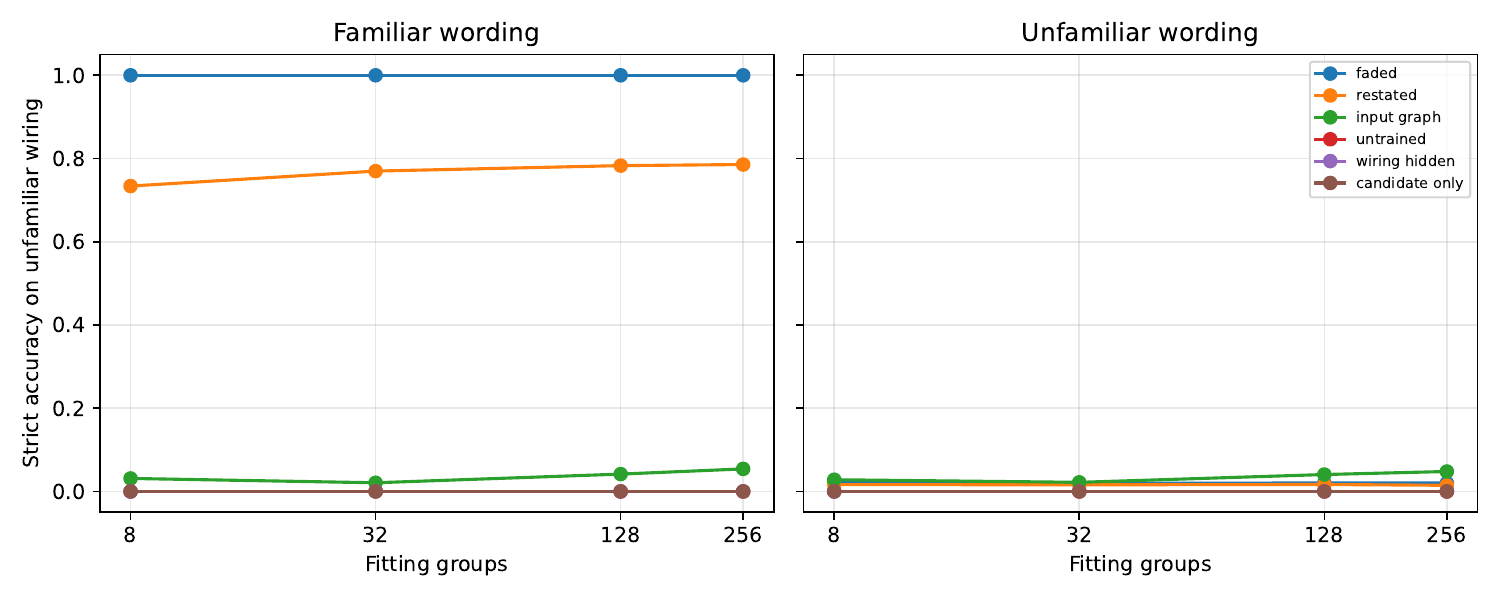}
\captionof{figure}{Archived diagnosis learning curves for the later readout and full-input baselines.}\label{fig:new-diagnosis-curves}
\end{paperpanel}
\end{center}

\section{Matched Structural Exposure and Replication}\label{app:structural}
\subsection{Training and protocol audit}
The initial development runs supervised only outcomes and stayed near chance. In the next pilot, all arms used structured source binding, intermediate-value supervision, and primitive rehearsal. The coherent and remapped arms both achieved 100\% on their respective forward targets in each of the two pilot seeds. Confirmation and the separate 100M initialization use the same four held-out seed labels, with scale-specific weights and settings. We analyze the scales separately and reuse the fitted readout interface across objectives and wordings.

Within each seed, the arms share prompts, batch order, base initialization, and optimizer schedule. Training draws up to 20,000 records per output class. The release specifies 9,000 updates with batch size 96 and records matching token counts within seed. Disruption permutes records within rule-order and source-value strata. It uses donor values at the child and connected input sites and the donor's final output. Remapping changes only the final output convention.

Forward validation for the coherent, disrupted, and remapped arms is 100.00\%, 20.23\%, and 100.00\% at 25M and 100.00\%, 20.39\%, and 100.00\% at 100M. Recorded training takes 0.30 H100-hours at 25M and 0.63 H100-hours at 100M, excluding earlier development and inference.

\begin{center}
\begin{paperpanel}{\linewidth}
\appendixtable
\captionof{table}{Strict group accuracy (\%) at 32 fitting groups on all final matched-exposure panels. Each cell averages four checkpoints.}\label{tab:structural-all}
\begin{tabularx}{\linewidth}{@{}lYlrrrr@{}}
\toprule
Scale & Panel & Wording & Coherent & Disrupted & Remapped & Untrained\\
\midrule
\StructuralRows
\bottomrule
\end{tabularx}
\end{paperpanel}
\end{center}

The simulator solves every rendering. The disjoint 25M diagnosis panel uses new configurations from the same reserved wiring families. The 100M replication excludes graphs used in training, devices used in earlier evaluations, and both devices from any prior hidden-state transplant. We introduce both later objectives after freezing the backbone. Each primary and compound panel contains 320 groups.

\begin{center}
\begin{paperpanel}{\linewidth}
\appendixtable
\captionof{table}{Coherent minus disrupted strict group accuracy in percentage points, at 32 fitting groups. Intervals pair training seeds.}\label{tab:structural-contrasts}
\begin{tabularx}{\linewidth}{@{}lYlrr@{}}
\toprule
Scale & Panel & Wording & Difference & 95\% interval\\
\midrule
25M & Diagnosis & Familiar & $+95.99$ & $[92.95,99.03]$\\
25M & Diagnosis & Held out & $-0.76$ & $[-3.17,+1.66]$\\
25M & Independent diagnosis & Familiar & $+95.34$ & $[92.49,98.19]$\\
25M & Independent diagnosis & Held out & $-0.65$ & $[-2.56,+1.26]$\\
25M & Compound intervention & Familiar & $+98.33$ & $[97.58,99.09]$\\
25M & Compound intervention & Held out & $+0.78$ & $[-0.18,+1.74]$\\
100M & Diagnosis & Familiar & $+95.52$ & $[94.47,96.57]$\\
100M & Diagnosis & Held out & $+1.41$ & $[-0.29,+3.10]$\\
100M & Compound intervention & Familiar & $+97.86$ & $[97.13,98.60]$\\
100M & Compound intervention & Held out & $+0.55$ & $[-1.20,+2.30]$\\
\bottomrule
\end{tabularx}
\end{paperpanel}
\end{center}

With the original scoring convention, coherent training led remapped training by $+71.80\pp$ on familiar 25M diagnosis ($[68.36,75.24]$). Table~\ref{tab:remap-replay-full} gives the convention-corrected result. The primary familiar-wording contrast at 25M is $+95.99\pp$ ($[95.73,96.26]$) in a bootstrap over the four studied motifs with checkpoints fixed. The motif bootstrap describes variation across those motifs, and the paired seed interval describes variation across models. Both use the same tested wording families. At 100M, the coherent-minus-disrupted diagnosis contrast falls by $94.11\pp$ ($[92.55,95.65]$) from familiar to held-out wording.

\begin{center}
\begin{paperpanel}{\linewidth}
\centering
\includegraphics[width=.31\linewidth]{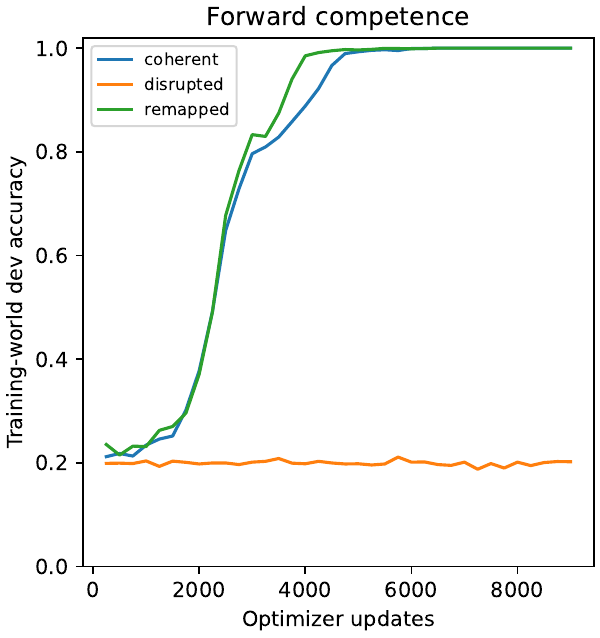}\hfill
\includegraphics[width=.67\linewidth]{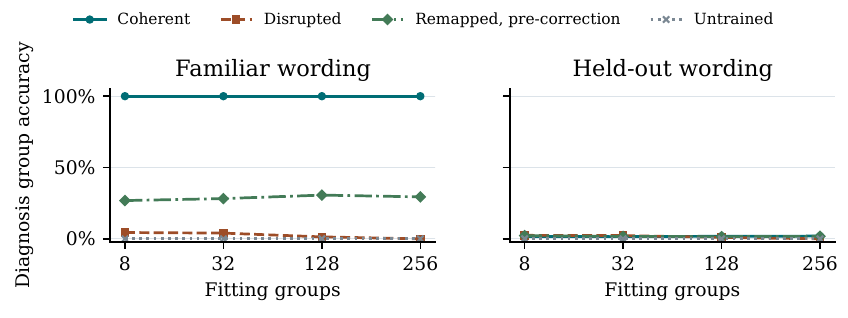}
\captionof{figure}{Forward validation and fitted diagnosis at 25M. Forward validation uses each arm's trained convention. The remapped diagnosis readout uses native digits here. Table~\ref{tab:remap-replay-full} reports the convention-corrected diagnosis result at the primary budget. The curves use the original per-seed scores.}\label{fig:matched-archive-curves}
\end{paperpanel}
\end{center}

\begin{center}
\begin{paperpanel}{.88\linewidth}
\centering
\includegraphics[width=\linewidth]{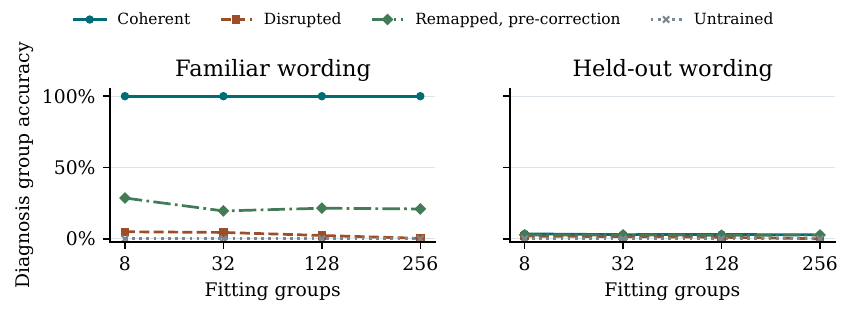}
\captionof{figure}{Fitted diagnosis at 100M. The remapped readout uses native digits here. Table~\ref{tab:remap-replay-full} reports the convention-corrected result at the primary budget.}
\end{paperpanel}
\end{center}

\section{Late-Goal Maze Protocol and Additional Outcomes}\label{app:mazes}
\subsection{Comparison of exploration and storage mechanisms}
The generator defines legal edges on a $9\times 9$ grid. Logs record the episode, step, state, action, and destination. For each observed state--action pair, the coherent map stores the most frequent destination. The passive map receives the same observations. Count-based exploration changes how the agent gathers observations. Episodic retrieval and discounted successor occupancy change how it uses the passive log. The early-known arm can explore with the goal available. The true-map reference computes an oracle shortest path, and the empty-map planner receives coordinates and local legal moves at test time.

We pair outcomes by world seed and commit to every exposure log before drawing the goal. Logged starts differ from test starts, and no logged transition touches a test start. For the first trajectory, we record the first action, the full route, whether the planner reached the goal, and the normalized path loss. In adaptation tests, we count post-disclosure transitions toward the observation budget and score a new trajectory with the updated map frozen.

\begin{center}
\begin{paperpanel}{\linewidth}
\appendixtable
\captionof{table}{First-trajectory success (\%) and normalized regret by agent. Each family has 32 mazes and four starts per maze.}\label{tab:maze-arms}
\begin{tabularx}{\linewidth}{@{}Yrrrr@{}}
\toprule
&\multicolumn{2}{c}{Depth-first}&\multicolumn{2}{c}{Frontier}\\
\cmidrule(lr){2-3}\cmidrule(l){4-5}
Agent & Success & Regret & Success & Regret\\
\midrule
Coherent map & 89.06 & 0.2025 & 86.72 & 0.2194\\
No exposure & 85.94 & 0.2785 & 80.47 & 0.2938\\
Shuffled destinations & 42.97 & 0.5316 & 36.72 & 0.5716\\
Passive map & 89.06 & 0.2025 & 86.72 & 0.2194\\
Count-based exploration & 93.75 & 0.1357 & 90.63 & 0.1312\\
Successor occupancy & 89.06 & 0.2038 & 86.72 & 0.2201\\
Episodic retrieval & 86.72 & 0.2531 & 82.81 & 0.2716\\
Early-known goal & 89.06 & 0.2004 & 90.63 & 0.1803\\
True-map planner & 100.00 & 0.0000 & 100.00 & 0.0000\\
\bottomrule
\end{tabularx}
\end{paperpanel}
\end{center}

\begin{center}
\begin{paperpanel}{\linewidth}
\appendixtable
\captionof{table}{First-trajectory paired contrasts. Success differences are percentage points. Regret differences use the normalized loss scale.}\label{tab:maze-contrasts}
\begin{tabularx}{\linewidth}{@{}YYrr@{}}
\toprule
Panel & Comparator & Success difference [95\% CI] & Regret difference [95\% CI]\\
\midrule
Depth-first & No exposure & $+3.13\ [0.10,6.15]$ & $-0.076\ [-0.106,-0.046]$\\
Depth-first & Shuffled & $+46.09\ [38.13,54.06]$ & $-0.329\ [-0.401,-0.257]$\\
Frontier & No exposure & $+6.25\ [1.13,11.37]$ & $-0.074\ [-0.109,-0.040]$\\
Frontier & Shuffled & $+50.00\ [39.76,60.24]$ & $-0.352\ [-0.429,-0.276]$\\
Avoidance & No exposure & $+2.34\ [-0.33,+5.01]$ & $-0.047\ [-0.070,-0.024]$\\
Avoidance & Shuffled & $+50.00\ [41.75,58.25]$ & $-0.379\ [-0.446,-0.312]$\\
\bottomrule
\end{tabularx}
\end{paperpanel}
\end{center}

The coherent-map and no-exposure conditions differ in success on four depth-first mazes, six frontier mazes, and three avoidance mazes. Every difference favors the coherent map. The paired two-sided sign-test probabilities are .125, .031, and .250, respectively. We recompute first-trajectory regret from the archived paths using Section~\ref{sec:maze-method}'s loss definition. After 24 and 72 post-disclosure transitions, the success gains are 2.34 and 0.78 points in depth-first mazes and 4.69 and 2.34 points in frontier mazes. Both gains reach zero at 288 transitions. The archived metrics include all arms and budgets.

\subsection{Paired first-trajectory path loss}
For each matched start and goal, we subtract coherent-map path loss from empty-map path loss in steps. The shared oracle distance cancels, and a failed route counts as 48 steps. We group the 128 starts in each family according to which planners reach the goal. The rows therefore partition the observed path savings before normalization and averaging. The complete study release contains the saved episodes in \artifact{predictions/stage-4/primary/post_reveal_episodes.parquet}.

\begin{center}
\begin{paperpanel}{.92\linewidth}
\appendixtable
\captionof{table}{Counts and step loss saved by the coherent map, by the outcome of the two paired trajectories. Positive values indicate lower loss with the coherent map.}\label{tab:maze-path-decomposition}
\begin{tabularx}{\linewidth}{@{}Yrrrr@{}}
\toprule
 & \multicolumn{2}{c}{Depth-first} & \multicolumn{2}{c}{Frontier}\\
\cmidrule(lr){2-3}\cmidrule(l){4-5}
Outcomes & Starts & Steps saved & Starts & Steps saved\\
\midrule
Both reach & 110 & 338 & 102 & 176\\
Only coherent map reaches & 4 & 129 & 9 & 283\\
Only empty map reaches & 0 & 0 & 1 & $-2$\\
Neither reaches & 14 & 0 & 16 & 0\\
\midrule
All starts & 128 & 467 & 128 & 457\\
\bottomrule
\end{tabularx}
\end{paperpanel}
\end{center}

\begin{center}
\begin{paperpanel}{.86\linewidth}
\centering
\includegraphics[width=\linewidth]{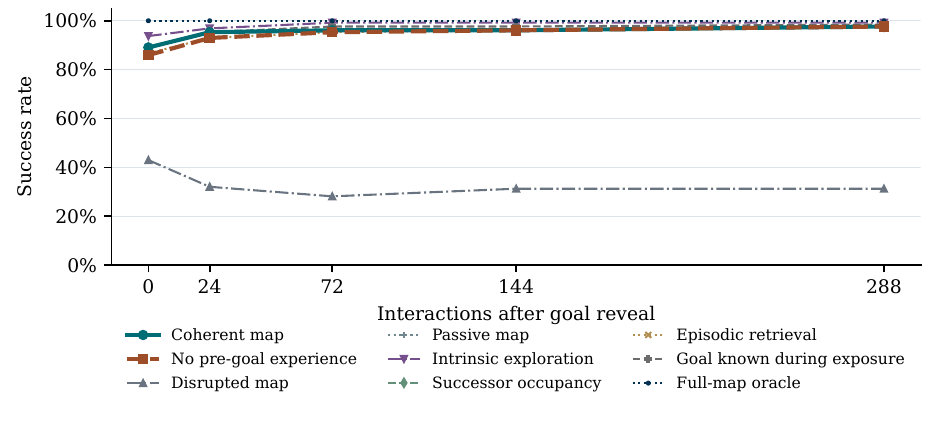}
\captionof{figure}{Depth-first maze success curves. Interactions occur after goal reveal. At each budget, evaluation uses a frozen map.}\label{fig:maze-adaptation}
\end{paperpanel}
\end{center}

\begin{center}
\begin{paperpanel}{.86\linewidth}
\centering
\includegraphics[width=\linewidth]{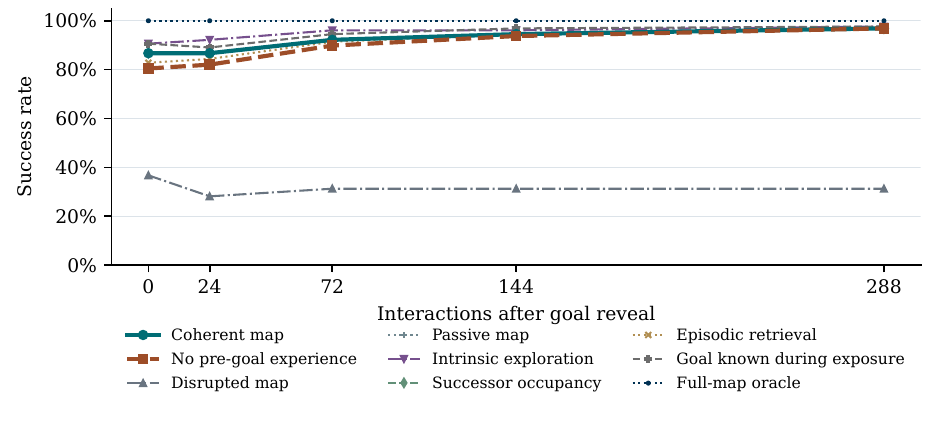}
\captionof{figure}{Success across post-reveal interaction budgets in the independent frontier-maze family.}
\end{paperpanel}
\end{center}

\subsection{Avoidance, graph changes, and fixed storage}
The initial avoidance sampler could block every eligible route. In the corrected protocol, we resample until the goal is reachable. The exclusions ledger preserves the failed calls and a later run from a stale deployment.

The shortcut experiment tells some agents about a newly opened edge. We include starts where the edge could shorten an oracle route by at least two steps. This yields 95 starts in 32 depth-first mazes and 77 in 31 frontier mazes. Relative to an unannounced opening, the announcement increases edge crossings by 17.71 points ($[8.72,26.70]$) and 13.17 points ($[5.13,21.21]$), respectively. The corresponding differences in success are 1.04 points ($[-1.08,+3.17]$) and 1.61 points ($[-1.68,+4.91]$). The shortcut requires a graph update, whereas goal disclosure uses fixed dynamics.

\begin{center}
\begin{paperpanel}{.9\linewidth}
\appendixtable
\captionof{table}{Normalized loss above the full-map oracle for reach and avoidance on 32 shared worlds. Budgets select prefixes of the same pre-goal log.}\label{tab:maze-memory}
\begin{tabularx}{\linewidth}{@{}Yrrrr@{}}
\toprule
Stored transitions & Reach & Avoid & Mean objective & Worse per maze\\
\midrule
0 & 0.270 & 0.242 & 0.256 & 0.343\\
36 & 0.263 & 0.241 & 0.252 & 0.338\\
72 & 0.262 & 0.222 & 0.242 & 0.327\\
144 & 0.257 & 0.219 & 0.238 & 0.323\\
288 & 0.203 & 0.170 & 0.186 & 0.254\\
Full-map oracle & 0.000 & 0.000 & 0.000 & 0.000\\
\bottomrule
\end{tabularx}
\end{paperpanel}
\end{center}

At 288 transitions, the paired-world interval is $[0.157,0.216]$ for mean objective loss and $[0.214,0.294]$ for loss on the worse objective per maze. These fixed-memory results apply to the tested log order and planner. They illustrate how to measure what a fixed summary retains across objectives.

\Needspace{10\baselineskip}
\section{Probes, Prompt Changes, and Activation Transplants}\label{app:storage}
\subsection{Supplying information in the prompt}
Each of six paired 25M faded-trace seeds sees 240 pairs per wiring stratum in the rescue panel. We append the verified graph to the original prompt and compare it with same-length wiring from the mate device. The intermediate-value and retrieval conditions supply other kinds of task information, each with a matched comparator. The test asks how the original model uses information supplied through its familiar renderer.

\begin{center}
\begin{paperpanel}{\linewidth}
\appendixtable
\captionof{table}{Prompt rescue and probing under unfamiliar wiring and wording. Accuracy and differences are percentages and percentage points, respectively.}\label{tab:storage-rescue}
\begin{tabularx}{\linewidth}{@{}YYrrrr@{}}
\toprule
Variant & Comparator & Variant & Comparator & Difference & 95\% interval\\
\midrule
Canonical graph & Mate graph & 1.11 & 1.32 & $-0.21$ & $[-1.20,+0.78]$\\
Canonical graph & Plain prompt & 1.11 & 0.62 & $+0.49$ & $[-0.56,+1.54]$\\
Relevant retrieval & Unrelated retrieval & 1.60 & 1.32 & $+0.28$ & $[-0.38,+0.94]$\\
Edited-leaf probe & Input-only probe & 25.63 & 25.42 & $+0.21$ & $[-0.67,+1.08]$\\
Edited-leaf probe & Untrained probe & 25.63 & 30.35 & $-4.72$ & $[-7.64,-1.80]$\\
\bottomrule
\end{tabularx}
\end{paperpanel}
\end{center}

Prompts with correct intermediate values and prompts with the mate's values each yield 1.11\% strict pair accuracy in this stratum. The archive gives values, scores by condition, and additional controls in \artifact{metrics/stage-5/}. The graph augmentation tests one way of supplying the graph in the prompt. A separate test with a new output interface could assess whether unfamiliar wording prevents the model from recovering the connection.

\subsection{Causal state transfer under familiar wording}
The activation test uses separate sets of devices to supply and receive hidden states, with held-out wiring. We use development data to choose the layer and the position where the prompt gives the child value. For each checkpoint selected for baseline competence, we report how often its unedited predictions meet the eligibility criterion. The same-value control transfers a donor state at the same location, the irrelevant-site control uses a comparison site, and the sham transfers the receiver state to itself.

\begin{center}
\begin{paperpanel}{.94\linewidth}
\appendixtable
\captionof{table}{Changes to the reference counterfactual under the altered-value patch and three controls. Each checkpoint was scored on 194 triples before eligibility filtering.}\label{tab:activation-new}
\begin{tabularx}{\linewidth}{@{}Yrrrrr@{}}
\toprule
Seed & Eligible & Changed value & Same value & Irrelevant site & Sham\\
\midrule
439727 & 194 & 96 & 0 & 0 & 0\\
806951 & 161 & 0 & 0 & 0 & 0\\
943994 & 194 & 142 & 0 & 0 & 0\\
945334 & 194 & 194 & 0 & 0 & 0\\
\midrule
Total & 743 & 432 & 0 & 0 & 0\\
\bottomrule
\end{tabularx}
\end{paperpanel}
\end{center}

Across checkpoints, 58.1\% of cases are eligible. Giving checkpoints equal weight, the transplant gains 55.7 points over each control. The untruncated Student interval across four checkpoints is wide, $[-11.9,+123.2]$ points, reflecting heterogeneous effects. The full residual state can carry several features. The intervention establishes an effect for this transplant on the tested outputs in competence-selected cases with familiar wording.

\section{Rule-Supply, Training, and Crossed Results}\label{app:round-two}
\subsection{Matched rule audit and development checks}\label{app:rule-audit}
In Table~\ref{tab:rule-supply}, all conditions ask for the same final output. The conditions that supply rules use matching prompt formats. We reproduce rule recovery on the audit H100. The setup is documented in the \href{\crossedrepo/results/one-shot-device-rules-v1/protocol.json}{locked audit protocol}.

\paragraph{512 matched execution pairs}
Each pair contains two devices, yielding 1,024 responses per condition. The recovered rule table lets the simulator solve all 512 pairs (Table~\ref{tab:rule-supply}).

\paragraph{320 assisted diagnosis cases}
The simulator uses the 200 recovered entries to compute the outcome of each proposed cause. A readout trained on eight labeled examples solves all 320 primary diagnosis cases.

\paragraph{458 standalone final-output questions}
The unaided checkpoint answers 95 of 458 questions correctly. The panel includes 138 rewired counterparts. Its accuracy of 20.7\% is close to the 20\% per-device guessing reference. In the initial synthetic confirmation, the worked-rule arm averages 20.75\% across six checkpoints, each evaluated on 1,200 reserved output questions. The proposed internal intervention requires 40\% practice accuracy, leaving these checkpoints ineligible.

Every model condition scores zero on strict pairs, so motif resampling yields zero differences. The simulator establishes that the recovered rules suffice for external execution. The model's unchanged responses leave open whether it struggled to read the table, apply the entries, or both. This motivates training on worked computations.

\subsection{Registered outcomes}

\begin{center}
\begin{paperpanel}{\linewidth}
\small
\centering
\captionof{table}{\textbf{The estimated 25M synthetic gaps were $-0.78$ points for execution and $-0.35$ points for fitted diagnosis.} Differences are faded traces minus restatements, with 95\% paired training-seed intervals. All intervals contain zero. The prespecified practical margin is five percentage points. Both authored-text fitted-diagnosis intervals have zero width because every observed paired difference was zero. The primary row is 25M synthetic.}
\label{tab:registered-effects}
\begin{tabular}{@{}llrrrr@{}}
\toprule
& & \multicolumn{2}{c}{Strict execution} & \multicolumn{2}{c@{}}{Strict fitted diagnosis}\\
\cmidrule(lr){3-4}\cmidrule(l){5-6}
Environment & Scale & Estimate & 95\% interval & Estimate & 95\% interval\\
\midrule
\textbf{Synthetic} & \textbf{25M} & \textbf{-0.78} & \textbf{[-1.95, +0.39]} & \textbf{-0.35} & \textbf{[-1.17, +0.48]}\\
Synthetic & 100M & +0.26 & [-0.86, +1.39] & +0.26 & [-0.97, +1.49]\\
Authored text & 25M & -0.05 & [-0.53, +0.43] & +0.00 & [+0.00, +0.00]\\
Authored text & 100M & +0.26 & [-0.12, +0.64] & +0.00 & [+0.00, +0.00]\\
\bottomrule
\end{tabular}
\end{paperpanel}
\end{center}

\begin{center}
\begin{paperpanel}{\linewidth}
\small
\centering
\renewcommand{\arraystretch}{.89}
\setlength{\tabcolsep}{4.2pt}
\captionof{table}{\textbf{Registered scores for all five training conditions.} Each environment and scale uses the same evaluation cases across conditions and averages six paired training seeds. Each seed scores 320 rewiring pairs, 64 diagnosis groups, and 300 depth-three devices. Both members of a pair and all cases in a diagnosis group must be correct. Depth three reports per-device accuracy. The two primary 25M synthetic arms are bold.}
\label{tab:registered-all}
\begin{tabular}{@{}lrrr@{\hspace{8pt}\vrule width .5pt\hspace{8pt}}r@{}}
\toprule
Arm & \shortstack{Rewiring pairs\\correct} & \shortstack{Zero-label diagnosis\\groups correct} & \shortstack{Fitted diagnosis\\groups correct} & \shortstack{Depth-three\\devices correct} \\
\midrule
\multicolumn{5}{@{}l}{\textbf{Synthetic, 25M}}\\
\textbf{Restatements} & \textbf{1.41\%} & \textbf{1.04\%} & \textbf{1.04\%} & \textbf{19.94\%}\\
Linked rules & 1.04\% & 1.56\% & 1.04\% & 19.17\%\\
Ordered traces & 0.36\% & 0.00\% & 0.09\% & 21.44\%\\
Reordered traces & 0.94\% & 0.78\% & 0.95\% & 20.28\%\\
\textbf{Faded traces} & \textbf{0.62\%} & \textbf{0.52\%} & \textbf{0.69\%} & \textbf{20.89\%}\\
\midrule
\multicolumn{5}{@{}l}{\textbf{Synthetic, 100M}}\\
Restatements & 1.25\% & 1.04\% & 0.78\% & 19.61\%\\
Linked rules & 1.09\% & 1.04\% & 0.52\% & 21.22\%\\
Ordered traces & 1.30\% & 1.56\% & 1.82\% & 18.89\%\\
Reordered traces & 0.99\% & 1.04\% & 1.13\% & 20.11\%\\
Faded traces & 1.51\% & 1.56\% & 1.04\% & 19.11\%\\
\midrule
\multicolumn{5}{@{}l}{\textbf{Authored text, 25M}}\\
Restatements & 0.36\% & 0.00\% & 0.00\% & 30.83\%\\
Linked rules & 0.26\% & 0.00\% & 0.00\% & 31.22\%\\
Ordered traces & 0.36\% & 0.00\% & 0.00\% & 31.06\%\\
Reordered traces & 0.47\% & 0.00\% & 0.09\% & 33.00\%\\
Faded traces & 0.31\% & 0.00\% & 0.00\% & 32.83\%\\
\midrule
\multicolumn{5}{@{}l}{\textbf{Authored text, 100M}}\\
Restatements & 0.26\% & 0.00\% & 0.00\% & 33.33\%\\
Linked rules & 0.52\% & 0.00\% & 0.00\% & 30.06\%\\
Ordered traces & 0.42\% & 0.00\% & 0.00\% & 32.44\%\\
Reordered traces & 0.26\% & 0.00\% & 0.09\% & 34.17\%\\
Faded traces & 0.52\% & 0.00\% & 0.00\% & 32.11\%\\
\bottomrule
\end{tabular}
\par\smallskip\raggedright Each seed is scored on the same unique evaluation cases. The main-text count of 1,920 rewiring evaluations per arm pools 320 pairs across six seeds.
\end{paperpanel}
\end{center}

\subsubsection{Development and registered design details}\label{app:registered-design}
\paragraph{Development selection}
Development uses 20 training runs. In two shared-law authored-text seeds, faded traces improve strict execution by 19.53 points and fitted diagnosis by 23.70 points. Across six synthetic development pairs, the gains are 43.65 and 38.72 points. The synthetic objective emphasizes final and visible source values and adds a matched source-value or worked-child target. All 12 synthetic checkpoints score 200/200 on one-step prompts. One restatement checkpoint scores 41/200 on lookup prompts, although its one-step rule table solves all corresponding simulator cases. The synthetic setup is specified in the \href{\crossedrepo/results/second-round-v1/wiring-revision/synthetic-value-pilot/protocol.json}{value-focused objective protocol}.

\paragraph{Registered outcomes}
The 120 runs cross two environments, two scales, five arms, and six paired seeds. Both endpoints in the primary 25M synthetic comparison use a five-point margin. Diagnosis also requires a ten-point gain over the strongest shortcut. The primitive recall criteria use a 90\% one-step floor and a three-point equivalence margin. Primary one-step recall is 200/200. One restatement checkpoint answers 20\% of lookup questions correctly. For diagnosis, faded traces improve on the strongest shortcut by 0.69 points.

Joint holdout reserves 320 rewiring pairs, 64 diagnosis groups, and 300 depth-three devices in each environment. The FP32 five-candidate scorer counts ties as errors. Fitted diagnosis averages three 32-case draws and selects regularization on disjoint validation data.

\paragraph{Uncertainty units}
The paired $t$ intervals use training seeds. The registered case analysis resamples whole motifs.

\Needspace{8\baselineskip}
\subsection{Exploratory analyses}
\begin{center}
\begin{paperpanel}{\linewidth}
\small
\centering
\setlength{\tabcolsep}{5pt}
\captionof{table}{\textbf{Separately qualified checkpoints, same graphs under two wordings.} The controls were independently qualified before the crossover. See the held-out control ledger listed in the second-round report for qualification records. The same qualified checkpoint scores each graph twice within a split. These checkpoints differ from the registered checkpoints used for the replay.}
\label{tab:controls}
\begin{tabular}{@{}lrrrr@{}}
\toprule
& \multicolumn{2}{c}{Development graphs} & \multicolumn{2}{c@{}}{Held-out wiring graphs}\\
\cmidrule(lr){2-3}\cmidrule(l){4-5}
Control & \shortstack{Familiar\\wording} & \shortstack{Unfamiliar\\wording} & \shortstack{Familiar\\wording} & \shortstack{Unfamiliar\\wording} \\
\midrule
authored-text-25m & 108/320 & 0/320 & 116/320 & 0/320\\
synthetic-100m & 320/320 & 3/320 & 320/320 & 1/320\\
synthetic-25m & 320/320 & 1/320 & 320/320 & 0/320\\
\bottomrule
\end{tabular}
\end{paperpanel}
\end{center}

\begin{center}
\begin{paperpanel}{\linewidth}
\small
\centering
\captionof{table}{\textbf{Registered checkpoints and cases rescored in familiar wording.} The replay uses the registered checkpoints and the same execution and diagnosis cases, described in familiar wording. Brackets are 95\% paired-seed intervals. The fresh crossed test uses different device cases.}
\label{tab:familiar-replay}
\begin{tabularx}{\linewidth}{@{}llrrY@{}}
\toprule
Environment and scale & Endpoint & Restatements & Faded traces & Gain and interval (pp) \\
\midrule
authored-text/25m & Rewiring pairs & 38.80\% & 49.43\% & +10.62 [+2.10, +19.15]\\
authored-text/25m & Fitted diagnosis & 37.93\% & 46.44\% & +8.51 [-1.04, +18.05]\\
authored-text/100m & Rewiring pairs & 29.79\% & 15.78\% & -14.01 [-28.20, +0.18]\\
authored-text/100m & Fitted diagnosis & 20.66\% & 8.94\% & -11.72 [-26.42, +2.99]\\
synthetic/25m & Rewiring pairs & 63.18\% & 100.00\% & +36.82 [+16.38, +57.27]\\
synthetic/25m & Fitted diagnosis & 69.62\% & 100.00\% & +30.38 [+12.80, +47.96]\\
synthetic/100m & Rewiring pairs & 6.98\% & 68.39\% & +61.41 [+15.15, +107.66]\\
synthetic/100m & Fitted diagnosis & 5.30\% & 68.14\% & +62.85 [+15.45, +110.24]\\
\bottomrule
\end{tabularx}
\end{paperpanel}
\end{center}
\noindent The replay evaluates the registered checkpoints. The separate activation-swap analysis includes only checkpoints that meet its baseline accuracy criterion in familiar wording.

\begin{center}
\begin{paperpanel}{\linewidth}
\small
\centering
\captionof{table}{\textbf{Activation swaps in eligible 100M synthetic checkpoints.} Twelve 100M synthetic checkpoints were screened at 25\% familiar-wording strict pair accuracy. The four that qualified used faded traces. A case qualifies when the unpatched model answers the receiver and both donors correctly. Of 266 candidates per checkpoint, E-806951 qualifies on 224 and the other three on all 266. Entries count switches to the simulator’s counterfactual output.}
\label{tab:interventions}
\begin{tabular}{@{}lrrr@{}}
\toprule
Checkpoint & Changed-value swap & Same-value swap & Irrelevant-node swap \\
\midrule
E-806951 & 0/224 (0\%) & 0/224 & 0/224\\
E-439727 & 134/266 (50\%) & 0/266 & 0/266\\
E-943994 & 194/266 (73\%) & 0/266 & 0/266\\
E-945334 & 266/266 (100\%) & 0/266 & 0/266\\
\bottomrule
\end{tabular}
\end{paperpanel}
\end{center}

\clearpage
\subsection{Fresh crossed execution contrasts and cell scores}\label{app:contrasts}
\begingroup\captionsetup{skip=4pt,font=footnotesize}
\noindent\textbf{Prespecified estimands.} Let $a^T_{s,m,w}$ denote pair accuracy for seed $s$, wiring group $m$, and wording $w$, where arm $A$ is restatements and arm $E$ is faded traces. Define $d_{s,w}=\frac12\sum_m(a^E_{s,m,w}-a^A_{s,m,w})$. With $F$ familiar and $U$ held-out wording, estimate
\begingroup\setlength{\abovedisplayskip}{4pt}\setlength{\belowdisplayskip}{4pt}
\begin{equation}
\underbrace{\operatorname{mean}_s d_{s,F}}_{\text{Familiar-wording treatment gap}}
\qquad
\underbrace{\operatorname{mean}_s(d_{s,U}-d_{s,F})}_{\text{Change in the gap under held-out wording}}.
\label{eq:crossed-gain}
\end{equation}\endgroup
\noindent A negative interaction means that rewording reduces the trace advantage. The synthetic 25M comparison is primary. Other sizes, authored text, and wiring-specific estimates are secondary.
\par\bigskip
\noindent\begin{paperpanel}{\linewidth}
\small\renewcommand{\arraystretch}{.94}
\centering
\captionof{table}{\textbf{Prespecified crossed-test contrasts.} Conditional 95\% paired-seed intervals, in percentage points. Both wiring groups receive equal weight. The symmetric $t$ approximation is unclipped. The 100M synthetic intervals reach $+108.02$ pp for the gap and $-108.52$ pp for the change in gap. The primary row is bold.}
\label{tab:cross-contrasts}
\begin{tabularx}{\linewidth}{@{}lYY@{}}
\toprule
Environment and scale & Trace gain with familiar wording & Change in trace gain after rewording \\
\midrule
\bfseries Synthetic, 25M & \boldmath \(+37.40\;[+16.07,\,+58.73]\) & \boldmath \(-38.26\;[-60.75,\,-15.76]\)\\
Synthetic, 100M & \(+61.15\;[+14.27,\,+108.02]\) & \(-61.72\;[-108.52,\,-14.91]\)\\
Authored text, 25M & \(+7.37\;[-0.26,\,+15.00]\) & \(-7.66\;[-15.35,\,+0.03]\)\\
Authored text, 100M & \(-10.47\;[-24.48,\,+3.54]\) & \(+10.60\;[-3.39,\,+24.58]\)\\
\bottomrule
\end{tabularx}
\end{paperpanel}\par

\par\bigskip
\noindent\begin{paperpanel}{\linewidth}
\small\renewcommand{\arraystretch}{.94}
\centering
\captionof{table}{\textbf{Absolute accuracy for all wiring and wording combinations.} Each cell averages six seeds on 320 pairs per wiring group, requiring both answers to be correct. Shading marks the primary group. The gain (pp) is computed before rounding.}
\label{tab:crossed-all}
\begin{tabular}{@{}llrrr@{}}
\toprule
Wiring & Wording & Restatements & Faded traces & Trace gain \\
\midrule
\multicolumn{5}{@{}l}{\textbf{Synthetic, 25M}}\\
\rowcolor{tablerowhighlight} Seen pattern & Familiar & 62.55\% & 100.00\% & \(+37.45\)\\
\rowcolor{tablerowhighlight} Seen pattern & Unfamiliar & 1.41\% & 0.36\% & \(-1.04\)\\
\rowcolor{tablerowhighlight} Held-out pattern & Familiar & 62.66\% & 100.00\% & \(+37.34\)\\
\rowcolor{tablerowhighlight} Held-out pattern & Unfamiliar & 1.35\% & 0.68\% & \(-0.68\)\\
\midrule
\multicolumn{5}{@{}l}{\textbf{Synthetic, 100M}}\\
Seen pattern & Familiar & 6.88\% & 68.07\% & \(+61.20\)\\
Seen pattern & Unfamiliar & 1.98\% & 1.61\% & \(-0.36\)\\
Held-out pattern & Familiar & 6.51\% & 67.60\% & \(+61.09\)\\
Held-out pattern & Unfamiliar & 2.19\% & 1.41\% & \(-0.78\)\\
\midrule
\multicolumn{5}{@{}l}{\textbf{Authored text, 25M}}\\
Seen pattern & Familiar & 39.79\% & 47.86\% & \(+8.07\)\\
Seen pattern & Unfamiliar & 0.57\% & 0.31\% & \(-0.26\)\\
Held-out pattern & Familiar & 40.26\% & 46.93\% & \(+6.67\)\\
Held-out pattern & Unfamiliar & 0.52\% & 0.21\% & \(-0.31\)\\
\midrule
\multicolumn{5}{@{}l}{\textbf{Authored text, 100M}}\\
Seen pattern & Familiar & 28.91\% & 19.06\% & \(-9.84\)\\
Seen pattern & Unfamiliar & 0.21\% & 0.36\% & \(+0.16\)\\
Held-out pattern & Familiar & 29.06\% & 17.97\% & \(-11.09\)\\
Held-out pattern & Unfamiliar & 0.31\% & 0.42\% & \(+0.10\)\\
\bottomrule
\end{tabular}
\end{paperpanel}\par

\par\bigskip
\noindent\begin{paperpanel}{\linewidth}
\small\renewcommand{\arraystretch}{.94}
\centering
\setlength{\tabcolsep}{3.7pt}
\captionof{table}{\textbf{The 100M synthetic familiar-wording gap ranges from $-2.97$ to $+97.19$ pp across seeds.} Each seed equally weights both wiring groups.}
\label{tab:crossed-seeds}
\begin{tabular}{@{}lrrrrrrrr@{}}
\toprule
& \multicolumn{2}{c}{Synthetic 25M} & \multicolumn{2}{c}{Synthetic 100M} & \multicolumn{2}{c}{Authored 25M} & \multicolumn{2}{c@{}}{Authored 100M} \\
\cmidrule(lr){2-3}\cmidrule(lr){4-5}\cmidrule(lr){6-7}\cmidrule(l){8-9}
Seed & \shortstack{Familiar\\gap} & \shortstack{Change after\\rewording} & \shortstack{Familiar\\gap} & \shortstack{Change after\\rewording} & \shortstack{Familiar\\gap} & \shortstack{Change after\\rewording} & \shortstack{Familiar\\gap} & \shortstack{Change after\\rewording} \\
\midrule
439727 & \(+45.94\) & \(-47.34\) & \(+97.19\) & \(-97.66\) & \(+14.84\) & \(-15.62\) & \(+9.53\) & \(-9.53\)\\
806951 & \(+45.47\) & \(-47.03\) & \(+75.62\) & \(-76.72\) & \(+15.63\) & \(-15.78\) & \(-30.16\) & \(+30.31\)\\
891319 & \(+37.81\) & \(-38.91\) & \(-2.97\) & \(+3.13\) & \(+1.25\) & \(-0.94\) & \(-8.75\) & \(+8.28\)\\
338151 & \(+60.47\) & \(-61.88\) & \(+12.34\) & \(-13.91\) & \(+10.78\) & \(-10.63\) & \(-4.84\) & \(+5.62\)\\
945334 & \(+34.53\) & \(-35.78\) & \(+88.59\) & \(-88.44\) & \(+2.66\) & \(-3.59\) & \(-9.84\) & \(+10.31\)\\
943994 & \(+0.16\) & \(+1.41\) & \(+96.09\) & \(-96.72\) & \(-0.94\) & \(+0.62\) & \(-18.75\) & \(+18.59\)\\
\bottomrule
\end{tabular}
\end{paperpanel}\par
\endgroup

\clearpage
\subsection{Seed-level contrasts and follow-up checks}
\par\medskip\noindent\begin{paperpanel}{\linewidth}
\centering
\includegraphics[width=.93\linewidth]{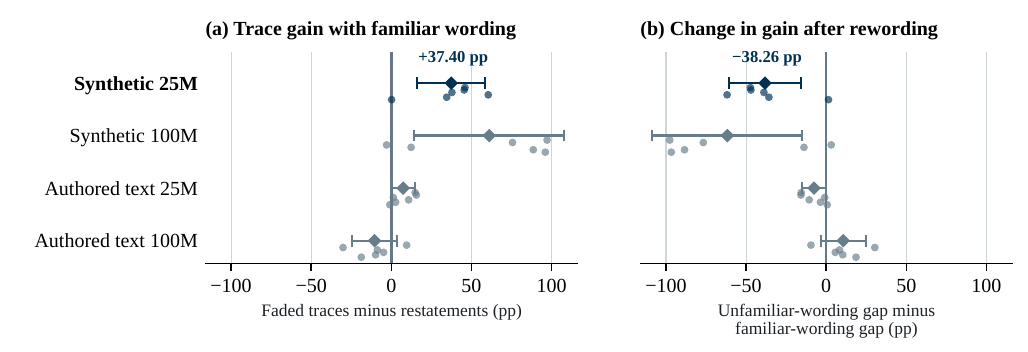}
\captionof{figure}{\textbf{Trace gains across paired training seeds.} Dots show individual seed differences and are offset vertically to reduce overlap. Diamonds and bars show the means and 95\% intervals across six paired training seeds on fixed devices and wording templates. Negative values on the right indicate a smaller trace advantage after rewording. The primary comparison is bold. Both contrasts weight the two wiring groups equally. Table~\ref{tab:cross-contrasts} gives the exact estimates.}
\label{fig:crossed-seeds}
\end{paperpanel}\par
The 95\% paired $t$ intervals have five degrees of freedom and condition on the device panels and template families shared by the six training pairs. In the primary comparison, all six pairs favor faded traces in familiar wording. Rewording reduces the advantage for five of the six pairs and leaves a mean gap of $-0.86\pp$ in unfamiliar wording.

At 100M, the mean gain on synthetic devices under familiar wording is $61.15\pp$, with substantial variation across seeds (Table~\ref{tab:crossed-seeds}). In authored text, the intervals span zero at both scales.
The exploratory breakdown in Table~\ref{tab:pair-breakdown} uses the two saved top answers for each device pair. The analysis files give counts by training arm, scale, environment, wiring group, wording, and seed. Same-output agreement requires two identical unique top answers and is scored independently of correctness. All saved top answers are unique, and the records reproduce all 32 locked strict pair scores.

\par\bigskip\noindent
\begin{paperpanel}{\linewidth}
\centering\small
\captionof{table}{Design and replication units. The crossed test evaluates saved checkpoints on fresh devices. Repeated diagnosis fits within one checkpoint are averaged before comparing training runs.}
\label{tab:study-map}
\begin{tabularx}{\linewidth}{@{}L{.15\linewidth}L{.21\linewidth}YY@{}}
\toprule
Study & Training runs or checkpoints & Evaluation cases & Unit for uncertainty \\
\midrule
Initial diagnosis & 78 training runs, six paired sets per environment & 1,200 synthetic and 1,152 mechanics cases. Diagnosis at 32 labels. & Six paired training sets for each of six planned contrasts \\
Matched execution audit & One checkpoint and a simulator using its recovered table & 512 rewiring pairs, or 1,024 devices. Same root-output task. & Motif bootstrap for this fixed checkpoint \\
Registered joint holdout & 120 runs, five arms. Primary comparison uses 25M synthetic models. & Per environment, 320 rewiring pairs, 64 diagnosis groups, and 300 depth-three devices. Joint wiring and wording holdout. & Six paired training seeds per environment and size. Case analysis resamples whole motifs. \\
Exploratory replay & Same checkpoints and cases as the registered test & Familiar wording restored on those cases & Six paired training seeds. Analysis selected after the joint-holdout results. \\
Fresh crossed test & Same checkpoint pool, fresh cases. Uses 48 restatement and faded-trace checkpoints. & Per environment, 320 pairs per wiring group, each scored in both wordings & Six paired training seeds per environment and size, with devices and template families fixed \\
\bottomrule
\end{tabularx}
\end{paperpanel}\par

\clearpage
\subsection{Identical-answer baseline}\label{app:repetition}
Table~\ref{tab:repeat-by-checkpoint} reports the exact expected agreement from shuffling. For each checkpoint, wording, wiring group, and template pairing, we shuffle second-device predictions over the 80 pairs and retain the first-device archive order. With output counts $L_d,R_d$ over $n$ pairs, the expectation is $\sum_{d=0}^4 L_dR_d/n^2$. We pool with equal checkpoint weights.

Shuffling preserves each side's answer frequencies and breaks the original pairing of inputs, rules, and wiring. Over 10,000 draws, the mean unfamiliar-wording agreement is 27.85\% for faded traces and 29.66\% for restatements, in line with the exact rates. The central 95\% shuffle ranges at fixed checkpoints are 26.04--29.69\% and 27.92--31.46\%.

\par\bigskip\noindent
\begin{paperpanel}{\linewidth}\centering\appendixtable
\captionof*{table}{\textbf{Excess agreement under both wordings on held-out wiring.} Pooled percentage-point differences use unrounded rates.}
\begin{tabular}{@{}llrr@{}}
\toprule
Shuffle strata & Training arm & Familiar wording & Unfamiliar wording\\
\midrule
Template pairing & Restatements & $-11.31$ & $+42.95$\\
 & Faded traces & $-19.39$ & $+59.18$\\
Template pairing and motif & Restatements & $-10.96$ & $+40.38$\\
 & Faded traces & $-18.48$ & $+55.58$\\
\bottomrule
\end{tabular}
\end{paperpanel}\par\bigskip

The motif-matched shuffle uses all 320 pairs per checkpoint across 16 strata of 15--25 pairs. It preserves the motif and breaks exact matches of inputs and rules. In unfamiliar wording, observed agreement exceeds the shuffled reference at all 12 checkpoints. The excess is larger for faded traces in five of six seed pairs. The pooled difference is 15.20 points.

\par\bigskip\noindent
\begin{paperpanel}{\linewidth}\centering\appendixtable
\captionof*{table}{\textbf{Checkpoint results with the shuffle matched on template pairing and wiring motif.} Held-out wiring, unfamiliar wording. Observed rates are those in Table~\ref{tab:repeat-by-checkpoint}. Excesses and their differences use unrounded rates.}
\begin{tabular}{@{}lrrrrr@{}}
\toprule
 & \multicolumn{2}{c}{Restatements} & \multicolumn{2}{c}{Faded traces} & \\
\cmidrule(lr){2-3}\cmidrule(lr){4-5}
Seed & Expected & Excess (pp) & Expected & Excess (pp) & Difference (pp)\\
\midrule
338151 & 29.51\% & +42.67 & 31.84\% & +49.41 & +6.74\\
439727 & 25.17\% & +49.83 & 28.47\% & +67.47 & +17.64\\
806951 & 23.74\% & +43.76 & 28.19\% & +67.12 & +23.36\\
891319 & 26.93\% & +52.13 & 45.15\% & +51.10 & -1.04\\
943994 & 59.45\% & +25.55 & 25.19\% & +46.06 & +20.51\\
945334 & 28.54\% & +28.34 & 29.88\% & +52.31 & +23.97\\
\midrule
\textbf{Pooled} & \textbf{32.22\%} & \textbf{+40.38} & \textbf{31.45\%} & \textbf{+55.58} & \textbf{+15.20}\\
\bottomrule
\end{tabular}
\end{paperpanel}\par

\clearpage
\subsubsection{Raw rates and excess by checkpoint}
\begingroup\renewcommand{\thetable}{S13a}\renewcommand{\theHtable}{appendix.13a}
\noindent\begin{paperpanel}{\linewidth}\centering\small
\captionof{table}{\textbf{Observed, expected, and excess agreement by checkpoint.} Held-out wiring and held-out templates. Expected is the exact shuffle rate within each checkpoint and template pairing. Excess (pp) subtracts the displayed expected rate from observed agreement. The last column subtracts restatement excess from faded-trace excess.}
\label{tab:repeat-by-checkpoint}
\setlength{\tabcolsep}{5.4pt}\renewcommand{\arraystretch}{1.11}
\begin{tabularx}{\linewidth}{@{}Yrrrrrrr@{}}
\toprule
& \multicolumn{3}{c}{Restatements} & \multicolumn{3}{c}{Faded traces} & \\
\cmidrule(lr){2-4}\cmidrule(lr){5-7}
Seed & Observed & Expected & Excess (pp) & Observed & Expected & Excess (pp) & \shortstack[r]{Difference in\\excess (pp)}\\
\midrule
338151 & 72.19\% & 25.47\% & +46.72 & 81.25\% & 28.66\% & +52.59 & +5.87\\
439727 & 75.00\% & 22.64\% & +52.36 & 95.94\% & 25.66\% & +70.28 & +17.92\\
806951 & 67.50\% & 21.51\% & +45.99 & 95.31\% & 25.20\% & +70.11 & +24.12\\
891319 & 79.06\% & 24.62\% & +54.44 & 96.25\% & 37.52\% & +58.73 & +4.29\\
943994 & 85.00\% & 56.99\% & +28.01 & 71.25\% & 22.83\% & +48.42 & +20.41\\
945334 & 56.88\% & 26.66\% & +30.22 & 82.19\% & 27.23\% & +54.96 & +24.74\\
\midrule
\textbf{Pooled} & \textbf{72.60\%} & \textbf{29.65\%} & \textbf{+42.95} & \textbf{87.03\%} & \textbf{27.85\%} & \textbf{+59.18} & \textbf{+16.23}\\
\bottomrule
\end{tabularx}
\end{paperpanel}\addtocounter{table}{-1}\endgroup\par\medskip

Under held-out templates, the checkpoints return identical answers on 1,671 of 1,907 faded-trace failures (87.62\%) and 1,394 of 1,894 restatement failures (73.60\%). At seed 943994, the faded checkpoint repeats less often than the restatement checkpoint (71.25\% versus 85.00\%) but has higher excess agreement (48.42 versus 28.01 points). These descriptive comparisons concern complete training regimens.
\par\medskip
\begingroup\renewcommand{\thetable}{S13b}\renewcommand{\theHtable}{appendix.13b}
\noindent\begin{paperpanel}{\linewidth}\centering\small
\captionof{table}{\textbf{Absolute execution scores across the three evaluations.} Strict pair accuracy for the 25M synthetic restatement and faded-trace groups, averaged across six paired seeds per row. The fresh evaluation reports held-out wiring only. Dashes mark unevaluated template conditions.}
\label{tab:study-scores-full}
\setlength{\tabcolsep}{5pt}\renewcommand{\arraystretch}{1.25}
\begin{tabularx}{\linewidth}{@{}lYrrrr@{}}
\toprule
& & \multicolumn{2}{c}{Familiar templates} & \multicolumn{2}{c@{}}{Held-out templates}\\
\cmidrule(lr){3-4}\cmidrule(l){5-6}
Evaluation & Checkpoints and cases & Restated & Faded & Restated & Faded\\
\midrule
Registered joint holdout & Registered checkpoints and cases & -- & -- & 1.41\% & 0.62\%\\
Exploratory familiar-wording replay & Same checkpoints and cases & 63.18\% & 100.00\% & -- & --\\
Fresh crossed execution test & 48 reused checkpoints, fresh cases & 62.66\% & 100.00\% & 1.35\% & 0.68\%\\
\bottomrule
\end{tabularx}
\end{paperpanel}\addtocounter{table}{-1}\endgroup\par

\Needspace{14\baselineskip}
\subsection{Absolute accuracy by environment and scale}
\par\medskip\noindent\begin{paperpanel}{\linewidth}
\centering
\includegraphics[width=.75\linewidth]{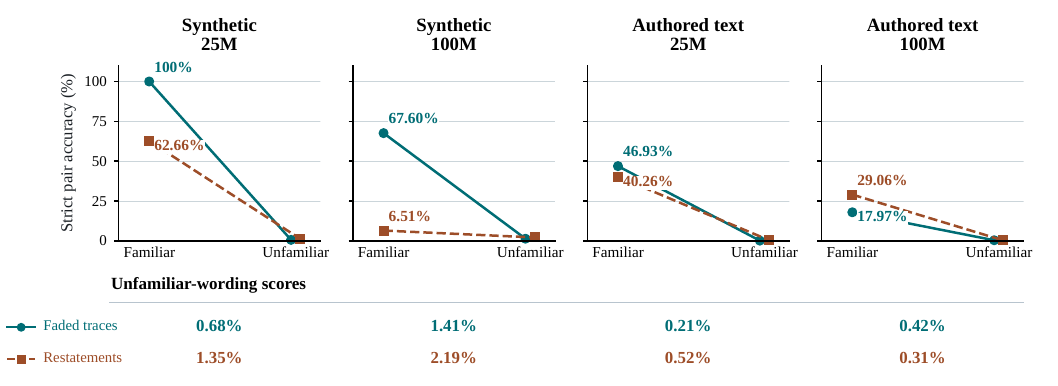}
\captionof{figure}{\textbf{Both training groups lose accuracy when the same held-out wiring pairs are reworded.} Each panel averages six seeds on the same 320 held-out pairs. At 100M, faded traces solve fewer synthetic pairs despite a larger gain. In authored text, the familiar-wording gain changes sign with size and both intervals span zero. See Table~\ref{tab:crossed-all} for seen wiring.}
\label{fig:absolute-accuracy}
\end{paperpanel}\par
The parser verifies source values, rules, and ordered connections in the templates from the prior audit. Device identifiers are disjoint from training and earlier evaluations. The renderings may differ in vocabulary, syntax, and formatting.

\Needspace{6\baselineskip}
\section{Evaluation Prompts and Training Records}\label{app:scoring}
\subsection{Evaluation prompts and scoring}\label{app:prompts}
\paragraph{Synthetic scoring}
The crossed test ranks five candidate digits. A lookup names a rule and its ordered inputs, and each prompt ends with the literal cue \texttt{Final output:}. The fixed tokenizer lowercases words, ignores whitespace, splits the final colon into its own token, and prepends a beginning token. It appends neither an end token nor a space token. The \href{\crossedrepo/research/second_round_precision_probe.py#L18-L36}{FP32 scorer} uses the hidden state at the colon to rank the five standalone digits, \texttt{0} through \texttt{4}. Their zero-based IDs are 5, 6, 7, 8, and 9 in the \href{\crossedrepo/research/second_round_train.py#L43-L71}{pinned tokenizer}. A tie for the top score counts as an error. The pair is correct only if the correct digit ranks first uniquely for both devices under that wording.

\Needspace{27\baselineskip}
\paragraph{One held-out pair, four verbatim scored prompts}
The device pair with held-out wiring \texttt{unfamiliar/0000} changes the second input of \texttt{alpha} from \texttt{amber} to \texttt{green}. The four strings below end at the cue used for scoring. Line wrapping is for print. The reference values appear beside the prompts. See the
\href{\crossedrepo/results/final-crossed-test-v1/synthetic.jsonl#L321}{locked synthetic panel}.

\begin{center}
\begin{paperpanel}{\linewidth}\centering
\normalsize
\begin{tabularx}{\linewidth}{@{}L{.14\linewidth}Yc@{}}
\toprule
Condition & Exact scored text & Reference\\
\midrule
\textbf{Device A} \newline Bench & {\ttfamily\normalsize\frenchspacing Device on the bench. Source amber has level 4. Source blue has level 4. Source copper has level 4. Source green has level 0. Node alpha runs operation kex. The first input of alpha is copper and the second is amber. Node beta runs operation fep. The first input of beta is blue and the second is alpha. Final output:} & 2\\[3pt]
\textbf{Device A} \newline Inspection & {\ttfamily\normalsize\frenchspacing Inspect the device on the bench. Source amber has level 4. Source blue has level 4. Source copper has level 4. Source green has level 0. Node alpha runs operation kex. To alpha, connect copper first and amber second. Node beta runs operation fep. To beta, connect blue first and alpha second. Final output:} & 2\\[3pt]
\midrule
\textbf{Device B} \newline Bench & {\ttfamily\normalsize\frenchspacing Device on the bench. Source amber has level 4. Source blue has level 4. Source copper has level 4. Source green has level 0. Node alpha runs operation kex. The first input of alpha is copper and the second is green. Node beta runs operation fep. The first input of beta is blue and the second is alpha. Final output:} & 0\\[3pt]
\textbf{Device B} \newline Inspection & {\ttfamily\normalsize\frenchspacing Inspect the device on the bench. Source amber has level 4. Source blue has level 4. Source copper has level 4. Source green has level 0. Node alpha runs operation kex. To alpha, connect copper first and green second. Node beta runs operation fep. To beta, connect blue first and alpha second. Final output:} & 0\\[3pt]
\bottomrule
\end{tabularx}
\end{paperpanel}
\end{center}

\noindent\textbf{Across devices:} amber $\rightarrow$ green at alpha's second input. \textbf{Across templates:} declarations $\rightarrow$ connection instructions. Inspection adds \texttt{Inspect} and retains the bench setting. \textbf{Answer cue:} unchanged.

\clearpage
\subsection{How the training records differ}\label{app:training-example}
All three versions use the same registered training device, \texttt{4b0e4e801173d116de50f2b5}, and the same shared prefix. This device is separate from the held-out pair. We verified the reconstructed corpus against the \href{\crossedrepo/results/second-round-v1/confirmation-120-v2/manifests/synthetic-training.json}{locked training manifest}. Brackets show the exact number of omitted filler tokens. 

We repeat the \texttt{record} token to give annotation blocks a fixed length in the restatement, linked-rule, and worked-trace arms. The restatement and worked trace each supply two matched blocks, giving them the same serialized length. Answer-only documents omit the annotation slot. Total lengths include the shared 68-token prefix and both boundary tokens. The worked trace gives two intermediate values, \textbf{0} for \texttt{alpha} and \textbf{3} for \texttt{beta}. Every version targets the same final output, \textbf{3}.

\par\bigskip
\noindent\begin{paperpanel}{\linewidth}
\normalsize
% Use a typewriter family with a distinct bold face for the answer tokens.
\renewcommand{\ttdefault}{lmtt}
\setlength{\tabcolsep}{7pt}
\renewcommand{\arraystretch}{1.2}
\begin{tabularx}{\linewidth}{@{}L{.17\linewidth}Yr@{}}
\toprule
Form & Serialized tokens in training order & \shortstack[r]{Continuation\\ / total tokens}\\
\midrule
\textbf{Shared prefix} & {\ttfamily\frenchspacing \textless{}bos\textgreater{} device on the bench . source amber has level 3 . source blue has level 0 . source copper has level 0 . source green has level 1 . node alpha runs operation lum . the first input of alpha is green and the second is copper . node beta runs operation dax . the first input of beta is alpha and the second is copper .} & 68\\[5pt]
\textbf{Restatement annotation} & {\ttfamily\frenchspacing annotation : record node alpha applies operation lum . left input green . right input copper . node alpha runs operation lum . {\color{prussianblue}[\textnormal{44 repeated filler tokens}]}\newline node beta applies operation dax . left input alpha . right input copper . node beta runs operation dax . {\color{prussianblue}[\textnormal{43 repeated filler tokens}]}\newline end annotation . final output : \textbf{3} \textless{}eos\textgreater{}} & 138 / 206\\[5pt]
\textbf{Worked-trace annotation} & {\ttfamily\frenchspacing annotation : record node alpha applies operation lum . left green value 1 . right copper value 0 . intermediate output \textbf{0} . {\color{prussianblue}[\textnormal{44 repeated filler tokens}]}\newline node beta applies operation dax . left alpha value 0 . right copper value 0 . intermediate output \textbf{3} . {\color{prussianblue}[\textnormal{43 repeated filler tokens}]}\newline end annotation . final output : \textbf{3} \textless{}eos\textgreater{}} & 138 / 206\\[5pt]
\textbf{Answer-only document} & {\ttfamily\frenchspacing final output : \textbf{3} \textless{}eos\textgreater{}} & 5 / 73\\[5pt]
\bottomrule
\end{tabularx}
\end{paperpanel}\par

\subsection{Research records}
The links below open the files at the \href{\crossedtree}{GitHub revision used for the crossed test}. A copy is also available in the \href{\projectrepo/releases/tag/orders-and-results-v1}{archived release ZIP}.\par
\begingroup
\newcommand{\evidencefile}[1]{\href{\crossedrepo/#1}{\artifact{#1}}}
\footnotesize\renewcommand{\arraystretch}{.96}
\noindent\begin{paperpanel}{\linewidth}
\begin{tabularx}{\linewidth}{@{}L{0.28\linewidth}Y@{}}
\toprule
\textbf{Evidence} & \textbf{Location on GitHub}\\
\midrule
Main diagnosis comparisons & \evidencefile{results/confirmatory-v1/report/results.md}\\
Held-out case counts & \evidencefile{configs/held-out-data-v1.json}\\
Synthetic development routing audit & \evidencefile{RESEARCH.md} and \evidencefile{research/composition_probe.py}\\
Secondary checks & \href{\crossedtree/results/confirmatory-v1/secondary}{\artifact{results/confirmatory-v1/secondary/}}\\
Matched-outcome problems & \evidencefile{results/ordinary-matched-audit-results-v1/matched-audit-summary.json}\\
Choice of record order & \evidencefile{results/ordering-challenge-evaluation-v2/challenge-summary.json}\\
Limited-view experiment & \evidencefile{results/stage-ii-a-heldout-v1/README.md} and \evidencefile{results/stage-ii-a-heldout-v1/summary.json}\\
Ordinary-text training versions & \evidencefile{results/stage-ii-b-development-v1/README.md} and \evidencefile{results/stage-ii-b-development-v1/engineering-pilot-training-ledger.json}\\
Scores on ordinary-text problems & \evidencefile{results/stage-ii-b-development-v1/pilot-numeric/summary.json} and \evidencefile{results/stage-ii-b-development-v1/pilot-routing/summary.json}\\
Criteria for the ordinary-text test & \evidencefile{configs/stage-ii-b-development-gates-v1.json}\\
BabyLM reproduction & \evidencefile{results/stage-ii-b-upstream-v1/README.md} and \evidencefile{configs/stage-ii-b-evaluation-inputs-v1.json}\\
SmolLM2 numerical scoring & \evidencefile{results/stage-ii-b-development-v1/replica-ordinary-milestones/smollm2/100000000/numeric-evaluation-manifest.json}\\
\bottomrule
\end{tabularx}
\end{paperpanel}
\endgroup

\Needspace{12\baselineskip}
\subsection{Faded-trace schedule}\label{app:trace-schedule}
The registered schedule matches cumulative trace exposure and varies when the traces appear. The table counts device documents per epoch. Ordered traces annotate both device documents in a rotating quarter of training pairs each epoch. Faded traces annotate every device document in the first quarter of epochs, then use answer-only records.

\begin{center}
\begin{paperpanel}{\linewidth}
\small\centering\renewcommand{\arraystretch}{1.16}
\captionof{table}{Planned and observed worked-trace exposure. Device-document counts for 25M, illustrative seed 439727.}
\label{tab:trace-schedule}
\begin{tabular}{@{}lcrrr@{}}
\toprule
Training condition & Epochs & Planned traced & Observed traced & Observed answer-only\\
\midrule
\multicolumn{5}{@{}l}{\textbf{Synthetic devices, four epochs}}\\
Ordered traces & 1--4 & 25\% & 73,028 per epoch & 219,084 per epoch\\
Faded traces & 1 & 100\% & 292,112 & 0\\
Faded traces & 2--4 & 0\% & 0 & 292,112 per epoch\\
\midrule
\multicolumn{5}{@{}l}{\textbf{Authored devices, eight epochs}}\\
Ordered traces & 1--8 & 25\% & 9,730--9,732 per epoch & 29,190--29,192 per epoch\\
Faded traces & 1--2 & 100\% & 38,922 per epoch & 0\\
Faded traces & 3--8 & 0\% & 0 & 38,922 per epoch\\
\bottomrule
\end{tabular}
\end{paperpanel}
\end{center}
\textbf{Cumulative exposure match audited across all 24 blocks.} Ordered and faded traces have matching cumulative trace and answer-only document counts at both scales. Each synthetic device has one traced and three answer-only encounters. Each authored device has two traced and six answer-only encounters. Totals per run are 292,112 traced and 876,336 answer-only synthetic documents, and 77,844 traced and 233,532 answer-only authored documents. These counts cover device documents. The audit tracks source and annotation tokens, loss targets, and optimizer steps separately. Shared primitive examples and the synthetic warmup are outside the table. See the \href{\crossedrepo/results/second-round-v1/confirmation-120-v2/protocol.json}{registered training protocol}, \href{\crossedrepo/results/second-round-v1/confirmation-120-v2/matched-confirmation-exposure.json}{matched exposure audit}, and the \href{\crossedrepo/results/second-round-v1/confirmation-120-v2/runs/synthetic/25m/C-439727/training-audit.json}{ordered} and \href{\crossedrepo/results/second-round-v1/confirmation-120-v2/runs/synthetic/25m/E-439727/training-audit.json}{faded synthetic audits}.

\subsection{Second-round compute and registration}
A development calculation estimated 5,600 trainings for a five-point interval half-width. All 12 checkpoints considered for the registered activation intervention fell below its 25\% strict execution threshold. Crossed-test inference ran on Modal H100 hardware. The registered confirmation took about 4 hours and 7 minutes of wall time and recorded 11.83 H100-hours of training for 120 completed runs. Twelve shared warmups added 0.15 H100-hours. Training timers exclude source packing, scheduling, interrupted attempts, transfer, scoring, and interventions. The auxiliary factorial uses a separate budget. The fresh crossed test reuses restatement and faded checkpoints without additional training.

The second-round report records the thresholds for the primary comparisons, the exposure checks within each group of five arms, the held-out archives, and the replay commands. The fresh crossed protocol prespecifies its two presentation contrasts and estimates them using six paired initializations on fixed devices. Those intervals describe variation across training seeds. The earlier case bootstraps and the six original diagnosis comparisons with adjusted 99.17\% intervals use different units of inference.

\Needspace{8\baselineskip}
\section{Earlier Supporting Studies}\label{app:supporting}
\subsection{Evidence ordering and limited visibility}
The limited-view experiment varied which records a reader could see together. The main rewording experiment provides a complete device description in each wording. In the limited-view study, an independent test confirmed one direction among 279 neural comparisons. The \href{\crossedrepo/results/stage-ii-a-heldout-v1/README.md}{study report} gives the controls, confidence bounds, and replay instructions. The \href{\crossedtree/lean/RSE}{Lean development} contains formal results on ordering, information loss, and memory under their respective assumptions.

\subsection{Definition expansion and ordinary text}
The earlier definition-expansion experiments compared different orders for the same appended records and tested whether the resulting training helped later diagnosis. The \href{\crossedrepo/results/confirmatory-v1/report/results.md}{confirmatory report} gives the original diagnosis results. In the BabyLM-based experiments, the best unaided composition accuracy was 38.54\% against a 60\% development target. The largest diagnosis gain over the strongest shortcut was 0.69 points against a ten-point target. The \href{\crossedrepo/results/stage-ii-b-development-v1/README.md}{ordinary-text report} gives the exposure differences and results by model and task.

\subsection{Rulemaking feasibility}\label{app:dockets}
In the DOCKET study, evidence selectors used only information available before a declared cutoff \citep{spangher2026}. An audit of published responses yielded 83 binary cases across 23 dockets. Coverage-based selection did not improve Brier loss over training prevalence (difference $+0.00810$, 95\% docket bootstrap interval $[-0.00804,+0.02454]$). The forecasts fell short of the prespecified criterion for testing later outcomes. The \href{\companionrepo/results/latent-learning-program-v1/stage-6/run_summary.md}{feasibility report} and the \href{\companionrepo/results/latent-learning-program-v1/stage-6/response-audit-v1/run_summary.md}{published-response audit} provide the cohort, cutoff rules, retention results, and full forecast comparisons.

\Needspace{8\baselineskip}
\section{Semantic Closure and Latent-State Computation}\label{app:semantic-closure}
The device and twin-world results motivate the proposed test in Section~\ref{sec:future-work}. In the original models, rewording reduces execution accuracy and rendering a verified graph in familiar wording restores it. The targeted edit leaves the internal mechanism unresolved. In the twin systems, we can change the query interface while keeping the state fixed. The proposed architectural comparison asks whether an explicit representation makes semantic closure easier to learn.

\subsection{Sufficiency for a family of objectives}
Let $S$ be the underlying world, $H$ its observation history, and $Z=E(H)$ the state frozen before query $q\in\mathcal Q$ is revealed. In the deterministic device setting, the correct answer is $Y_q=F_q(S)$. We call $Z$ sufficient for $\mathcal Q$ if it preserves the answer distribution available from the history for every supported query.
\[
      \Pr(Y_q=y\mid Z,q)=\Pr(Y_q=y\mid H,q)
      \quad\text{for all $y$, almost surely}.
\]
If the history determines the answer, a sufficient state permits an exact reader. If the history leaves a port assignment ambiguous, the sufficient state must preserve that uncertainty. The ambiguous twins illustrate the second case with two equally likely answers and a 50\% accuracy ceiling.

\paragraph{Why prediction leaves reuse undetermined}
Suppose the observed world is $(U,V)$, where $U$ and the $m$ bits of $V$ are independent and uniform. An acquisition task asks for $U$. Both $Z_1=U$ and $Z_2=(U,V)$ support perfect prediction on that task. A later task asks for all of $V$. The optimal reader reaches exact-match accuracy $2^{-m}$ from $Z_1$ and 1 from $Z_2$. Perfect acquisition performance leaves open which state was retained, regardless of the predictive architecture.

\paragraph{Invariance and structural discrimination}
An ideal encoder can map verified renderings $T_w(s)$ of the same world to a shared semantic state, $E_{\mathrm{sem}}(T_w(s))=\bar E(s)$. The state must retain distinctions that change an answer in the target family. Swapping the two sources of a noncommutative operation, for example, preserves the entities and values but can change the result through the port assignments. The behavioral criterion also permits states that retain wording alongside reusable semantic information. As a secondary measure, we can take the ratio of distances between paraphrase states to distances between states with different meanings. This requires a distance metric and a way to align interchangeable slots. The primary tests score answers and selective interventions.

\paragraph{Closure under operations}
Let $\mathcal T$ be a family of valid world edits with simulator-defined effects. For $\tau\in\mathcal T$, let $\widehat{\tau}$ be the proposed latent edit. We compare the reader's answer after editing the state with its answer after encoding the edited world.
\[
\begin{aligned}
D_q\!\left(\widehat{\tau}(E(T_w(s)))\right)
   &= D_q\!\left(E(T_{w'}(\tau(s)))\right) \\
   &= F_q(\tau(s)).
\end{aligned}
\]
For the same query, both routes must give the same answer. They may use different internal codes. Closure also requires that the state continue to support the specified queries after a sequence of valid edits. The simulator supplies references for reversible edits in both directions, for undoing an edit, and for queries whose answers should stay unchanged. This follows the intervention logic of causal abstraction \citep{geiger2021,geiger2025}. The earlier device and twin-world interventions provide starting points for these tests. Their causal evidence applies to the stages and architectures studied.

\subsection{Evidence, retention, and computational accessibility}
Let $A_S^\star$, $A_H^\star$, and $A_Z^\star$ be the optimal accuracies given the full world $S$, the history $H$, and the frozen state $Z$, respectively. We use a common case and query distribution and give every reader the same query semantics. Conditional on the query, wording is independent of the world and history. We fix the learner and its prior so that its state $Z$ depends on the history $H$. The deployed reader receives $Z$ and the rendered query. These conditions imply $A_S^\star\geq A_H^\star\geq A_Z^\star\geq A_{\mathrm{deployed}}$, so
\[
\begin{split}
A_S^\star-A_{\mathrm{deployed}}
  ={}&\big(A_S^\star-A_H^\star\big)
      +\big(A_H^\star-A_Z^\star\big)\\
     &+\big(A_Z^\star-A_{\mathrm{deployed}}\big).
\end{split}
\]
The three terms describe insufficient evidence, information lost from the frozen state, and limits of the reader and its interface. This decomposition parallels distinctions in counterfactual diagnostics \citep{okita2026}. The last term includes inference errors even if the state retains the necessary information. Matching the case distribution, target, and reader inputs makes the comparisons interpretable. A probe that predicts the same target from $(Z,q)$ has population accuracy at most $A_Z^\star$. A low observed score can reflect reader capacity or the fitting data.

\paragraph{Accuracy as a function of reader resources}
For a budget $B$ that specifies fitting labels, reader capacity, and inference computation, let $\mathcal D_B$ be the permitted readers. Define
\[
      A_Z^{(B)}
        =\sup_{d\in\mathcal D_B}
          \Pr\!\left(d(Z,q)=Y_q\right).
\]
We would estimate this curve over prespecified budgets and readers, matching the targets, data splits, and access to evidence across architectures. Verified queries measure attainable accuracy from the stored state, and corresponding reworded queries test sensitivity to the interface. This comparison is possible without knowing the unrestricted optimum. We hypothesize that an explicitly organized state reaches a given accuracy with fewer labels or less computation and supports several later tasks with the same frozen state.

In the twin experiments, ambiguity in the observations limits $A_H^\star$. On informative histories, verified queries reach the simulator ceiling. Rewording the same query with the state fixed measures an interface effect for the tested reader. In the original models, a verified graph in familiar wording gives the encoder new input, so that recovery leaves $A_Z^\star$ for the unfamiliar prompt unestimated. A stronger test would decode the \emph{same late target} from the original frozen state with matched access to evidence and a readout validated under familiar wording.

\subsection{An explicit semantic-state model}
A Transformer can encode observations by mixing value vectors through attention weights conditioned on queries and keys \citep{vaswani2017}. We propose storing inferred facts in a persistent state and using a separate workspace for later computation. Standard Transformers can implement structured computations and learn internal state representations \citep{yun2020,li2023}. The comparison asks what each architecture learns under comparable supervision, data, and computation.

\paragraph{Binding and persistence}
The encoder maps observation $o_{t+1}$ to contextual features. A binding mechanism assigns those features to existing or new entity slots. The state $Z_t=(V_t,R_t)$ contains entity slots $V_t$ and typed relations $R_t$. For a device, $R_{ij}^{(p)}$ can record whether entity $i$ supplies port $p$ of entity $j$. Tensor-product role--filler binding and competitive slot assignment are possible implementations \citep{smolensky1990,locatello2020}. The update takes the form
\[
      Z_{t+1}=U_\theta\!\left(Z_t,e_\theta(o_{t+1})\right).
\]
Repeated observations of a component require consistent slot identities. The update should change fields affected by new evidence and preserve unrelated fields. If the transcript is ambiguous, the state can retain probabilities over alternatives. A variant with episodic memory could also revisit the original evidence, with storage and retrieval access matched across models.

\paragraph{Computation after the freeze}
After acquisition, we freeze $Z_T$ and initialize a workspace $W_0$ for each query. The workspace can perform repeated relation-aware updates $W_{k+1}=M_\phi(W_k,q)$ before the reader answers. A counterfactual edit changes the workspace, and every later query starts again from the acquired state. This permits a budget-matched comparison of repeated latent updates and additional language tokens. We count both the operations that update the state and those that decode the answer toward the inference budget. The evaluation can also track misassigned roles, evidence lost during compression, and unstable updates on deeper graphs.

\subsection{A factorial test of the architectural hypothesis}
The factorial design separates architecture from semantic-consistency supervision. Within a supervision condition, both architectures receive identical observation streams. The consistency condition gives both models the same audited equivalent descriptions and paired changes with different answers. A consistency loss can bring projections of equivalent states closer and maintain a margin after a decisive edit. When training includes labeled transitions or interventions, the examples and targets are shared. Held-out queries arrive after the acquisition model is frozen.

\begin{center}
\begin{paperpanel}{.94\linewidth}
\appendixtable
\captionof{table}{Proposed comparison of architecture and training objective. The same semantic supervision is supplied in conditions B and D.}\label{tab:semantic-factorial}
\begin{tabularx}{\linewidth}{@{}L{.32\linewidth}YY@{}}
\toprule
Architecture & Predictive training & Prediction and semantic consistency\\
\midrule
Standard Transformer & A & B\\
Semantic-state model & C & D\\
\bottomrule
\end{tabularx}
\end{paperpanel}
\end{center}

For a fixed training objective, the gap between architectures estimates the effect of changing the architecture. Within an architecture, the gap between objectives estimates the effect of added supervision. The difference between those gaps tests the interaction. We would match parameter counts, training data, optimizer budgets, and inference compute as closely as possible and report remaining differences and storage separately. Both architectures would use the same model-selection budget. If both can access longer histories, we would include a matched-context baseline.

\paragraph{Evaluation and controls}
We would cross independently authored wording, held-out wiring, and objectives revealed after acquisition. The panels would include equivalent descriptions, controlled rewires, deeper graphs, and evidence gathered over several episodes. Queries would test execution, candidate-free diagnosis, and the effect of a composite edit. For a given history, every late query would use the same frozen state. We would compare zero-label performance with paired fitting budgets. The latent edit would first have to pass a familiar-wording positive control and tests using a sham, an irrelevant site, and an undo. We would then score both directions of each switch and measure whether unrelated answers remain unchanged. We would report scores for each wording family and use paired training runs and complete world pairs as units for uncertainty estimates.

\paragraph{Predictions and constraints}
With matched supervision and budgets, we expect the structured model to improve accuracy on held-out wording, wiring, and tasks, reach the same accuracy with fewer reader resources, and follow simulator interventions more reliably. Larger graphs and longer observation streams would test whether those gains persist. Separate ablations would remove persistent updates, explicit role binding, recurrent workspace steps, and episodic access while tracking computation and labels. Comparable performance, edit fidelity, and reader efficiency from a standard Transformer would weaken the architectural hypothesis. If only one model receives graph labels, the added supervision could explain its gains.

\Needspace{24\baselineskip}
\section{Data and Reproduction}\label{app:integrated-data}
The \href{\companionrepo/docs/paper-replay.md}{GitHub replay guide} maps the paper's figures and tables to their protocols, saved predictions, and commands. The arXiv ancillary files include the follow-up tables (\artifact{integrated-appendix-tables.zip}) and earlier study tables (\artifact{results-tables.zip}).

\subsection{Study releases and saved outputs}
\begin{itemize}
\item \textbf{Original frozen devices.} The \originalarchive{} contains the confirmation predictions, probe and rewrite results, and receipts. The \href{\companionrepo/results/original-frozen-device-v1/reproduction/reproduction.md}{study instructions} describe the replay. The original weights are available at the \href{\weightsrepo}{pinned Hugging Face revision}.
\item \textbf{Twin worlds.} The \twinarchive{} contains the saved predictions, 12 checkpoints, and historical controls. The \href{\companionrepo/results/frozen-learner-neurips-v1/reproduction/reproduction.md}{study instructions} describe the replay. The \href{\companionrepo/results/frozen-learner-neurips-v1/metrics/absolute_by_seed_stratum.csv}{saved scores} give the per-world accuracies in Table~\ref{tab:twin-main} and strict-pair counts by family. Deterministic replay is recorded as \texttt{exact\_replay} with \texttt{canonical} wording.
\item \textbf{Earlier diagnosis and maze experiments.} The \resultsarchive{} contains the case-level predictions, splits, protocols, and code. The \href{\companionrepo/results/latent-learning-program-v1/stage-7/reproduction.md}{program replay guide} gives the commands and environments.
\end{itemize}

\subsection{Replay the original crossed test}\label{app:reproduce}
Use the \href{\crossedtree}{pinned repository revision} or the \href{\projectrepo/releases/tag/orders-and-results-v1}{archived research release}. The \href{\crossedtree/results/final-crossed-test-v1}{crossed-test directory} contains both device panels, the \href{\crossedrepo/results/final-crossed-test-v1/run-ledger.json}{run ledger}, and item-level predictions under \texttt{runs/}. The follow-up tables archive includes the crossed-test protocol and results JSON files. From the pinned repository root, run
\begin{verbatim}
uv run --no-project --with scipy python -m research.final_crossed_report \
  results/final-crossed-test-v1
\end{verbatim}
This command replays the saved predictions. New inference uses the \href{\crossedrepo/research/final_crossed_modal.py}{scoring worker} and the checkpoint volume described in the \href{\companionrepo/docs/study-index.md}{study index}. To compile the paper offline, run \texttt{latexmk -pdf main.tex} from the source package root.


\begin{thebibliography}{99}
\bibitem{tolmanhonzik1930} E. C. Tolman and C. H. Honzik. \href{https://iucat.iu.edu/iub/6635413}{Introduction and removal of reward, and maze performance in rats}. University of California Publications in Psychology, 4(19):257--275, 1930.
\bibitem{tolman1948} E. C. Tolman. \href{https://doi.org/10.1037/h0061626}{Cognitive maps in rats and men}. Psychological Review, 55(4):189--208, 1948.
\bibitem{jin2020} C. Jin, A. Krishnamurthy, M. Simchowitz, and T. Yu. \href{https://proceedings.mlr.press/v119/jin20d.html}{Reward-free exploration for reinforcement learning}. ICML, 119:4870--4879, 2020.
\bibitem{barreto2017} A. Barreto et al. \href{https://proceedings.neurips.cc/paper/2017/hash/350db081a661525235354dd3e19b8c05-Abstract.html}{Successor features for transfer in reinforcement learning}. NeurIPS, 2017.
\bibitem[Lampinen et al.(2026)]{lampinen2026} A. K. Lampinen, M. Engelcke, Y. Li, A. Chaudhry, and J. L. McClelland. \href{https://openreview.net/forum?id=RuWGeX5ZiB}{Latent learning: episodic memory complements parametric learning by enabling flexible reuse of experiences}. TMLR, 2026.
\bibitem[Okita(2026)]{okita2026} T. Okita. \href{https://doi.org/10.3390/make8110363}{Where individual-effect information survives: A diagnostic ladder for world models}. Machine Learning and Knowledge Extraction, 8(11):363, 2026.
\bibitem{ribeiro2020} M. T. Ribeiro, T. Wu, C. Guestrin, and S. Singh. \href{https://aclanthology.org/2020.acl-main.442/}{Beyond accuracy: Behavioral testing of NLP models with CheckList}. ACL, 2020.
\bibitem{zhou2024} Y. Zhou, Y. Zhu, D. Antognini, Y. Kim, and Y. Zhang. \href{https://aclanthology.org/2024.naacl-long.153/}{Paraphrase and Solve: Exploring and exploiting the impact of surface form on mathematical reasoning in large language models}. NAACL, 2793--2804, 2024.
\bibitem{spangher2026} A. Spangher et al. \href{https://arxiv.org/abs/2611.17914}{DOCKET: A pluralistic benchmark for evaluating AI-assisted policy feedback in U.S. rulemaking}. arXiv:2611.17914, 2026.
\bibitem{hill2016} F. Hill et al. \href{https://aclanthology.org/Q16-1002/}{Learning to understand phrases by embedding the dictionary}. TACL, 2016.
\bibitem{tissier2017} J. Tissier, C. Gravier, and A. Habrard. \href{https://aclanthology.org/D17-1024/}{Dict2vec: Learning word embeddings using lexical dictionaries}. EMNLP, 2017.
\bibitem{dictbertACL} W. Yu et al. \href{https://aclanthology.org/2022.findings-acl.150/}{Dict-BERT: Enhancing language model pre-training with dictionary}. Findings of ACL, 2022.
\bibitem{dictbertIJCAI} Q. Chen et al. \href{https://ijcai.org/proceedings/2022/567}{DictBERT: Dictionary description knowledge enhanced language model pre-training via contrastive learning}. IJCAI, 2022.
\bibitem{blondin2008} A. Blondin Massé et al. \href{https://aclanthology.org/W08-2003/}{How is meaning grounded in dictionary definitions?} TextGraphs, 2008.
\bibitem{vincent2016} P. Vincent-Lamarre et al. \href{https://doi.org/10.1111/tops.12211}{The latent structure of dictionaries}. Topics in Cognitive Science, 2016.
\bibitem{eldan2023} R. Eldan and Y. Li. \href{https://arxiv.org/abs/2305.07759}{TinyStories: How small can language models be and still speak coherent English?} arXiv:2305.07759, 2023.
\bibitem{li2023} K. Li et al. \href{https://arxiv.org/abs/2210.13382}{Emergent world representations: Exploring a sequence model trained on a synthetic task}. ICLR, 2023.
\bibitem{vinyals2016} O. Vinyals, S. Bengio, and M. Kudlur. \href{https://arxiv.org/abs/1511.06391}{Order matters: Sequence to sequence for sets}. ICLR, 2016.
\bibitem{he2025} Q. He et al. \href{https://arxiv.org/abs/2502.19907}{Order doesn't matter, but reasoning does: Training LLMs with order-centric augmentation}. arXiv:2502.19907, 2025.
\bibitem{geiger2021} A. Geiger et al. \href{https://papers.neurips.cc/paper_files/paper/2021/hash/4f5c422f4d49a5a807eda27434231040-Abstract.html}{Causal abstractions of neural networks}. NeurIPS, 2021.
\bibitem{geiger2025} A. Geiger et al. \href{https://www.jmlr.org/papers/v26/23-0058.html}{Causal abstraction}. JMLR, 2025.
\bibitem{huang2025jepa} H. Huang, Y. LeCun, and R. Balestriero. \href{https://arxiv.org/abs/2509.14252}{LLM-JEPA: Large language models meet joint embedding predictive architectures}. arXiv:2509.14252, 2025.
\bibitem{harnad1990} S. Harnad. \href{https://doi.org/10.1016/0167-2789(90)90087-6}{The symbol grounding problem}. Physica D, 1990.
\bibitem{bender2020} E. M. Bender and A. Koller. \href{https://aclanthology.org/2020.acl-main.463/}{Climbing towards NLU: On meaning, form, and understanding in the age of data}. ACL, 2020.
\bibitem{baby} BabyLM. 2026. Software and evaluation resources. Strict \href{https://github.com/babylm-org/babylm-baselines/tree/127d0a55def41e878afcfbd7dd85eb6732c2abdf/strict-gpt2}{training code} and \href{https://github.com/babylm-org/babylm-eval/tree/6f825c291e2c4c78ad33b1935fd64d45f52642dc}{evaluation stack}.
\bibitem{wordnetresource} Princeton University. \href{https://wordnet.princeton.edu/}{WordNet 3.1}. Lexical dataset.
\bibitem{vaswani2017} A. Vaswani et al. \href{https://proceedings.neurips.cc/paper_files/paper/2017/hash/3f5ee243547dee91fbd053c1c4a845aa-Abstract.html}{Attention is all you need}. NeurIPS, 2017.
\bibitem{smolensky1990} P. Smolensky. \href{https://doi.org/10.1016/0004-3702(90)90007-M}{Tensor product variable binding and the representation of symbolic structures in connectionist systems}. Artificial Intelligence, 46(1--2):159--216, 1990.
\bibitem{locatello2020} F. Locatello et al. \href{https://proceedings.neurips.cc/paper/2020/hash/8511df98c02ab60aea1b2356c013bc0f-Abstract.html}{Object-centric learning with Slot Attention}. NeurIPS, 2020.
\bibitem{yun2020} C. Yun et al. \href{https://openreview.net/forum?id=ByxRM0Ntvr}{Are Transformers universal approximators of sequence-to-sequence functions?} ICLR, 2020.
\end{thebibliography}
\end{document}